\pdfoutput=1
\documentclass[10pt,twocolumn,letterpaper]{article}

\usepackage{paperstyle}

\usepackage{multirow}
\usepackage{makecell}
\usepackage{algorithm}
\usepackage{algpseudocode}
\usepackage{amsthm}
\usepackage{bm}
\usepackage{pifont}
\usepackage{microtype}

\renewcommand{\paragraph}[1]{\vspace{.35em}\noindent\textbf{#1}}

\newcommand{\method}{SPADE\xspace}
\newcommand{\solattn}{Sol-Attn\xspace}
\newcommand{\sparge}{SpargeAttn\xspace}
\newcommand{\svgtwo}{SVG2\xspace}
\newcommand{\wan}{Wan2.1-T2V-14B\xspace}
\newcommand{\motion}{Motion100\xspace}

\newcommand{\R}{\mathbb{R}}
\newcommand{\E}{\mathbb{E}}
\newcommand{\vq}{\bm{q}}
\newcommand{\vk}{\bm{k}}
\newcommand{\vv}{\bm{v}}
\newcommand{\vr}{\bm{r}}
\newcommand{\vo}{\bm{o}}
\newcommand{\Ks}{\bm{k}^{\star}}
\newcommand{\Vs}{\bm{v}^{\star}}

\theoremstyle{plain}
\newtheorem{proposition}{Proposition}

\theoremstyle{remark}

\AtBeginDocument{%
  \crefname{proposition}{Prop.}{Props.}
  \Crefname{proposition}{Proposition}{Propositions}
  \crefname{corollary}{Cor.}{Cors.}
  \crefname{algorithm}{Alg.}{Algs.}
  \Crefname{algorithm}{Algorithm}{Algorithms}
  \crefname{equation}{Eq.}{Eqs.}
}

\AtBeginDocument{\setlength{\abovedisplayskip}{3pt plus 1pt minus 1pt}\setlength{\belowdisplayskip}{3pt plus 1pt minus 1pt}}

\definecolor{linkblue}{rgb}{0.21,0.49,0.74}
\usepackage[pagebackref,breaklinks,colorlinks,allcolors=linkblue]{hyperref}

\newif\ifcommenton
\commentonfalse
\ifcommenton

\newcommand{\ds}[1]{\textcolor{magenta}{[Debopam: #1]}}
\newcommand{\pranav}[1]{\textcolor{blue}{[Pranav: #1]}}
\newcommand{\hongjie}[1]{\textcolor{brown}{[Hongjie: #1]}}
\newcommand{\divya}[1]{\textcolor{orange}{[Divya: #1]}}
\newcommand{\alexey}[1]{\textcolor{purple}{[Alexey: #1]}}

\else
\newcommand{\ds}[1]{}
\newcommand{\pranav}[1]{}
\newcommand{\hongjie}[1]{}
\newcommand{\divya}[1]{}
\newcommand{\alexey}[1]{}
\fi

\title{SPADE: Sparse Attention for Video Diffusion Transformers Without the Knee}

\author{
Debopam Sanyal$^{1}$ \quad
Pranav Maneriker$^{2}$ \quad
Divya Kothandaraman$^{2}$ \quad
Hongjie Chen$^{2}$ \\
Fan Du$^{2}$ \quad
Joshua Kimball$^{2}$ \quad
Alexey Tumanov$^{1}$ \\[0.5em]
$^{1}$Georgia Institute of Technology \qquad $^{2}$Dolby Laboratories
}

\begin{document}
\twocolumn[{%
\renewcommand\twocolumn[1][]{#1}%
\maketitle
\vspace{-2.2em}
\begin{center}
  \captionsetup{type=figure}
  \begin{subfigure}[b]{0.322\linewidth}
    \centering
    \includegraphics[width=\linewidth]{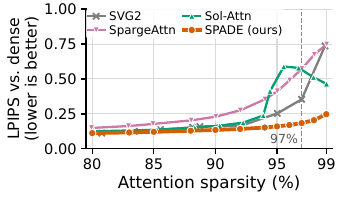}
    \caption{LPIPS against sparsity}
    \label{fig:teaser-curve}
  \end{subfigure}\hfill
  \begin{subfigure}[b]{0.658\linewidth}
    \centering
    \includegraphics[width=\linewidth]{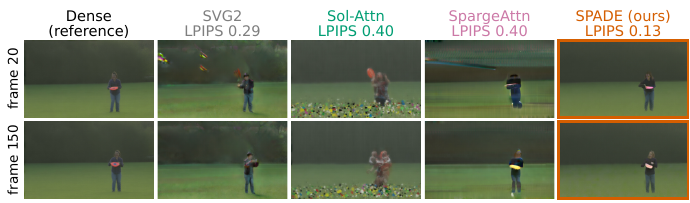}
    \caption{One prompt at 97\% sparsity}
    \label{fig:teaser-frames}
  \end{subfigure}
  \vspace{-0.4em}
  \caption{\textbf{\method removes the knee in sparse attention for video diffusion.}
  (a)~Mean LPIPS against dense generation on 100 high-motion prompts with \wan. \solattn~\cite{solattn} and \sparge~\cite{spargeattn} deteriorate sharply above about 94\% sparsity. \svgtwo~\cite{svg2} stops at 88.7\% with its official settings and deteriorates in the same way when we relax them (points above 88.7\%). \method has the lowest LPIPS from 83\% sparsity upward.
  (b)~Frames 20 and 150 of a representative prompt, with the LPIPS of each video (selection in Sup.~\cref{supp:qual-selection}).}
  \label{fig:teaser}
\end{center}
\vspace{0.1em}
}]

\begin{abstract}
Video diffusion transformers spend a large share of their inference compute on self-attention.
Training-free block-sparse attention cuts this cost by computing only a few key blocks for each block of queries (a row).
We show that the methods that reach high sparsity share a knee, that is, an abrupt failure mode.
The fidelity of generated videos degrades slowly up to about 94\% sparsity and then deteriorates sharply.
We trace the knee to two causes: rows that are left with almost no exactly computed key blocks, and blocks that are skipped and dropped instead of being approximated.
We find that while calibrated and adaptive budgets do not fix this knee, a uniform per-row budget with approximated skipped blocks removes the knee.
With this motivation, we introduce \textbf{\method}, which approximates each skipped block with a query-anchored summary.
The summaries also improve other block selections that give every row a minimum budget.
As the sparsity at which a video breaks varies from prompt to prompt, \method also optionally certifies each attention call from exact attention on a few sampled queries and raises the budget of calls that fail the check.
On VBench prompts and at 12 sparsity levels from 80\% to 99\%, \method lowers LPIPS by up to 71\% relative to the baselines and by up to 19\% relative to the uniform budget.
At 97\% sparsity, \method breaks no video, while 69--79\% of the baseline videos are broken (LPIPS above 0.5).
Further, we provide a CUDA kernel that computes a \method attention call up to 27$\times$ faster than dense attention and up to 2.1$\times$ faster than a baseline's reference kernel at equal sparsity.
\end{abstract}

\section{Introduction}
\label{sec:intro}

Diffusion transformers (DiTs)~\cite{ddpm,ldm,dit} generate high-resolution videos~\cite{wan,hunyuanvideo,cogvideox,moviegen,ltxvideo,latte}, but generation is slow: a few seconds of video take minutes to hours on one GPU.
Every denoising step in video DiTs runs self-attention~\cite{transformer} over all space-time tokens, and the cost of self-attention grows with the square of the number of tokens.
A 10-second, 480$\times$832 video from \wan~\cite{wan} has 63{,}960 tokens and takes 38 minutes to generate on an NVIDIA A40 GPU.
Although it already runs an optimized dense kernel, self-attention takes more than half of the total time.
For a 20-second video, generation takes two hours and the share of self-attention is larger still.
Optimized kernels such as FlashAttention~\cite{flashattention,flashattention2} lower the constant of the cost of attention but keep it quadratic, and caching~\cite{pab,teacache,deepcache,fastercache} reuses computation across denoising steps without making an attention call cheaper.
Making each attention call cheaper is complementary to both approaches and matters more as videos get longer.

Training-free sparse attention makes attention calls cheaper~\cite{svg,svg2,spargeattn,solattn,radialattention,xattention}.
These methods split the attention matrix into blocks and compute exactly only those blocks (\emph{exact} blocks) selected by a cheap \emph{router} using thresholds (\solattn~\cite{solattn}), top-$k$ rules (\sparge~\cite{spargeattn}), or semantic clusters (\svgtwo~\cite{svg2}).
The \emph{sparsity} is the share of the attention matrix that is not computed exactly.
Most methods drop the \emph{skipped} blocks~\cite{spargeattn,svg,svg2}, while \solattn approximates each skipped block with a single pooled key and value.
Longer videos need higher sparsity: at a fixed sparsity, the attention of a video that is twice as long costs four times as much, so keeping the cost proportional to the length means raising the sparsity, for example from 95\% to 97.5\%.
Existing methods are evaluated at one or a few sparsity levels, mostly below 90\%~\cite{svg2,spargeattn,solattn}, so their behavior at higher sparsity is unknown.

We find that these methods fail abruptly at higher sparsity.
We sweep 12 sparsity levels from 80\% to 99\% with \solattn and \sparge on \wan, using 100 high-motion prompts.
For each video generated with sparse attention, we measure LPIPS~\cite{lpips}, a learned perceptual distance, against the video generated with dense attention from the same prompt and seed (\cref{fig:teaser-curve}).
LPIPS rises slowly up to about 94\% sparsity and then rises sharply: we call this point the \emph{knee}.
We define a video to be \emph{broken} when its LPIPS exceeds 0.5 (other cutoffs give the same ranking; Sup.~\cref{supp:broken-definition}); such videos show noise, streaks, or a blurred image that does not move (\cref{fig:teaser-frames} shows milder cases).
\solattn breaks 31\% of the videos at 95\% sparsity and 69\% at 97\%, and \sparge breaks 79\% at 97\%.
\svgtwo stops at 88.7\% sparsity with its official settings; when we relax them, it breaks 3 of 20 videos at 97\% and all 20 at 99\%.
The knee is not specific to this setting.
We find it in five further experiments, each of which changes one factor: a second model, HunyuanVideo~\cite{hunyuanvideo}; 30 prompts drawn at random from VBench~\cite{vbench}; a second noise seed; a higher resolution; and a video twice as long (\cref{sec:generalize}).
The sparsity at which a video breaks also varies from prompt to prompt: at a given sparsity, some videos are intact while others are broken.
A sparsity that works on a few test prompts can therefore break the video of the next prompt with no warning to the user.

\begin{figure}[t]
  \centering
  \includegraphics[width=\linewidth]{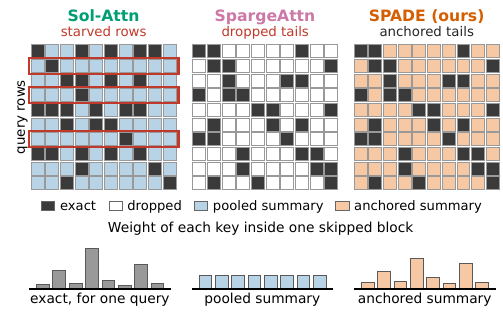}
  \vspace{-0.8em}
  \caption{\textbf{The two causes of the knee and what \method changes}.
  \emph{Top:} each cell is a pair of a query row and a key block.
  \solattn leaves some rows with almost no exact blocks, and \sparge drops the blocks it skips.
  \method gives every row the same number of exact blocks and approximates every skipped block.
  \emph{Bottom:} a pooled summary weights the keys of a skipped block equally; the anchored summary of \method weights them as the mean query does, which is closer to the attention of an individual query.}
  \label{fig:overview}
  \vspace{-0.5em}
\end{figure}

We study where the knee comes from and how to remove it.
By exchanging routers and the treatment of skipped blocks within one kernel, we find two causes of the knee (\cref{fig:overview}, top).
The first is \emph{starved rows}: a threshold router, as in \solattn, leaves some blocks of queries (\emph{rows}) with almost no exactly computed blocks.
At 97\% sparsity, a quarter of the rows of \solattn keep only the three blocks next to their own position, and these rows cause 41\% of the error of the attention output.
The second is \emph{dropped tails}: a method that drops its skipped blocks, as \sparge and \svgtwo do, loses all the attention that these blocks carry.
When we add pooled approximations of the skipped blocks to the block selection of \sparge, its LPIPS at 99\% sparsity falls from 0.74 to 0.25 (\cref{tab:causes}).

Motivated by this, we make two simple design changes: every row computes the same number of exact blocks, and each skipped block is approximated with a pooled key and value.
This \emph{uniform budget} removes the knee: on the 100 prompts, it breaks 1 video at 98\% sparsity and 5 at 99\%.
A natural next step is to give more exact blocks to the parts of the model that need them most.
We test four such schemes, which assign different numbers of exact blocks to different denoising steps, layers, heads, or rows (\cref{sec:alloc}).
Above 90\% sparsity, none lowers LPIPS by more than 4\% relative to the uniform budget.
Thus, fidelity at high sparsity is limited not by how the exact blocks are distributed but by the approximation of the skipped blocks, which hold most of the attention.

To approximate the skipped blocks more accurately, we introduce \textbf{\method}, which keeps the uniform budget and replaces the pooled key and value of each skipped block with a \emph{query-anchored summary}.
A pooled summary is the (dimension-wise) mean of the keys and values in a block, so every key counts equally, even the keys that no query attends to.
The anchored summary instead weights the keys of a block by how much the mean query of the attention head attends to each of them (\cref{fig:overview}, bottom).
It therefore reproduces the attention of the mean query exactly and stays accurate for the queries close to it.
We prove that the anchored summary never overestimates the attention that a skipped block receives (\cref{prop:sandwich}).
It is as cheap to use as a pooled summary, because each skipped block is still replaced by a single key and value.

We evaluate \method on \wan and HunyuanVideo~\cite{hunyuanvideo} at sparsity levels up to 99\% (\cref{sec:experiments}).
\method lowers LPIPS by up to 71\% relative to \solattn and \sparge and by up to 19\% relative to the uniform budget, and it breaks no video at 97\% sparsity, where the two baselines break 69--79\% of the videos on \wan.
The kernel of \method computes an attention call up to 27$\times$ faster than dense attention and up to 2.1$\times$ faster than the kernel of \solattn at equal sparsity, and end-to-end generation is up to 2.5$\times$ faster than with dense attention (\cref{sec:runtime}).

Because the sparsity at which a video breaks varies from prompt to prompt, \method can also optionally check every attention call: it computes exact attention for a few sampled queries and raises the number of exact blocks when too many of them have a large error (\cref{sec:verify}).
For example, this check adds 5\% to the generation time of \method and rescues all 3 videos that \method breaks at 98--99\% sparsity.
Our contributions are summarized below:
\begin{itemize}[leftmargin=*,topsep=2pt,itemsep=1pt]
  \item We show that training-free sparse attention methods for video DiTs have a knee: on \wan, their fidelity degrades slowly up to about 94\% sparsity and then fails abruptly. We trace the knee to starved rows and dropped tails, and show that a uniform budget with approximated skipped blocks removes it.
  \item We present \textbf{\method}, which approximates each skipped block with a query-anchored summary that provably never overestimates the attention of the block. \method lowers LPIPS by up to 71\% relative to existing methods and by up to 19\% relative to the uniform budget, and its kernel is up to 27$\times$ faster than dense attention.
  \item The anchored summaries also improve other block selections that give every row a minimum number of exact blocks~\cite{spargeattn}, and an optional check at runtime certifies each attention call at a 5\% time cost for \method.
\end{itemize}
\section{Related Work}
\label{sec:related}
\vspace{-0.4em}

\paragraph{Training-free sparse attention for video DiTs.}
Sparse VideoGen~\cite{svg} assigns a spatial or temporal mask to each attention head.
\svgtwo~\cite{svg2} clusters queries and keys and estimates attention weights from cluster centroids.
For each query cluster, it selects key clusters in descending order of estimated weight until their cumulative weight reaches a fraction $p$ of the total (top-$p$ selection).
\sparge~\cite{spargeattn} selects blocks using attention weights estimated from mean-pooled queries and keys, and runs a quantized kernel~\cite{sageattention,sageattention2}.
Radial Attention~\cite{radialattention} uses a static mask whose spatial windows shrink with increasing temporal distance.
XAttention~\cite{xattention} uses antidiagonal sums to score blocks, and AdaSpa~\cite{adaspa} uses an online block mask search.
All of these methods drop skipped blocks.
\solattn~\cite{solattn} selects blocks using scores from mean-pooled queries and keys, with a separate threshold for each block of queries (row), and approximates skipped blocks using pooled keys and values.
\method uses the same scores but assigns every row the same number of exact key blocks and replaces the pooled summaries with query-anchored summaries.

\paragraph{Other acceleration approaches.}
Several approaches~\cite{vsa,slidingtile,spargeattn2,sla} adapt video DiTs to sparse attention through training or fine-tuning, whereas \method does not require any training or fine-tuning.
Caching~\cite{pab,teacache,ditfastattn,deepcache,fastercache} reuses computation across denoising steps and complements \method's acceleration of individual attention calls (\cref{sec:runtime}), as do step distillation~\cite{progdist,consistency,dmd} and token merging~\cite{tome,tomesd}.

\paragraph{Approximating the tail, and guarantees.}
Scatterbrain~\cite{scatterbrain} combines sparse~\cite{reformer,bigbird} and low-rank~\cite{linformer,nystromformer} attention approximations.
SLA~\cite{sla} uses linear attention~\cite{linearattention,performer} to compensate for marginal blocks while dropping negligible ones.
\method approximates every skipped block with a query-anchored summary.
Several sparse attention methods for long-context language models~\cite{streamingllm,h2o,quest,minference} discard the contributions of unselected tokens.
MagicPIG~\cite{magicpig} estimates attention outputs through locality-sensitive hashing (LSH) sampling, while vAttention~\cite{vattention} adapts sampling budgets to user-specified approximation-error tolerances.
On video DiTs, such per-query certificates need 27--96\% attention density (Sup.~\cref{supp:row-certificates}).
\method instead computes exact attention for sampled queries and uses a statistical test to assess whether the fraction of queries exceeding an error tolerance is acceptably small (\cref{sec:verify}).

\section{Problem Setting}
\label{sec:background}
\vspace{-0.4em}

\paragraph{Attention as a sum over key blocks.}
Consider one self-attention head over $T$ tokens, with queries, keys, and values $\vq_i,\vk_j,\vv_j\in\R^d$, where $i,j\in\{1,\dots,T\}$, and scale $s=1/\sqrt{d}$.
We partition the key-value pairs into $n=\lceil T/b\rceil$ contiguous blocks $B_1,\dots,B_n$, each containing at most $b$ tokens.\footnote{$b{=}64$; $n{=}1000$ for \wan with 161 frames at $480\times832$.}
For a query $\vq$, define the block $B$'s \emph{unnormalized attention mass} and \emph{attention-weighted mean value} as
\begin{equation}
  m_B(\vq) = \sum_{j\in B} e^{s\,\vq^\top\vk_j},
  \qquad
  \bm{\mu}_B(\vq) = \sum_{j\in B} \frac{e^{s\,\vq^\top\vk_j}}{m_B(\vq)}\,\vv_j ,
  \label{eq:block}
\end{equation}
and exact attention is the mass-weighted mixture $\vo(\vq)=\sum_B m_B(\vq)\,\bm{\mu}_B(\vq)\,/\,\sum_B m_B(\vq)$.

\paragraph{Block-sparse attention.}
For each block of at most $b$ queries (a \emph{row}), a \emph{router} selects key blocks $\mathcal{A}$ to compute exactly.
A \emph{tail rule} estimates $m_B$ and $\bm\mu_B$ for the remaining blocks $\mathcal{S}$ as $\hat m_B$ and $\hat{\bm\mu}_B$, giving
\begin{equation}
  \hat\vo(\vq) = \frac{\sum_{B\in\mathcal{A}} m_B\bm\mu_B + \sum_{B\in\mathcal{S}} \hat m_B\hat{\bm\mu}_B}{\sum_{B\in\mathcal{A}} m_B + \sum_{B\in\mathcal{S}} \hat m_B}.
  \label{eq:sparse}
\end{equation}
\emph{Dropping} sets $\hat m_B=0$.
\solattn uses a \emph{pooled} rule with the mean key $\bar\vk_B$ and mean value $\bar\vv_B$ of the block: $\hat m_B{=}|B|\,e^{s\vq^\top\bar\vk_B}$ and $\hat{\bm\mu}_B{=}\bar\vv_B$.
Pooling uses one query-key dot product per query and skipped block, versus $|B|$ for exact attention.
For nonempty $\mathcal{A}$ and $\mathcal{S}$, dropping gives
\begin{equation}
  \hat\vo - \vo = (1-\gamma)\,\bigl(\bm\mu_{\mathcal{A}} - \bm\mu_{\mathcal{S}}\bigr),
  \label{eq:drop}
\end{equation}
where $\gamma$ is the share of mass in $\mathcal{A}$ and $\bm\mu_{\mathcal{A}},\bm\mu_{\mathcal{S}}$ are the mass-weighted value means of the exact and skipped blocks.
With uniform routing on Wan2.1-T2V-1.3B at 95\% sparsity, skipped blocks carry 69\% of attention mass (median; \cref{sec:analysis}), so dropping can incur substantial error when the retained and skipped value means differ.

\paragraph{Sparsity.}
In the main experiments, all methods use dense self-attention for the first 4 of 20 denoising steps (the \emph{warmup}) and the first transformer layer at every step, following common practice~\cite{svg,svg2}.
We report \emph{sparse-stage sparsity}: the fraction of video-token query-key pairs excluded by each method's routing mask in the remaining calls.
\cref{sec:runtime} reports wall-clock time.

\section{Analyzing the Knee}
\label{sec:knee}
\vspace{-0.4em}

\paragraph{Setup.}
We generate 10-second videos (161 frames, 480$\times$832, 63{,}960 tokens) with \wan~\cite{wan}, 20 UniPC steps~\cite{unipc}, classifier-free guidance~\cite{cfg} scale 5, and seed 0.
For evaluation and comparison, we use \motion, a set of 100 VBench~\cite{vbench} prompts with large motion.
We compare each sparse video with the dense video from the same prompt and seed using LPIPS~\cite{lpips} (our primary metric), PSNR, and SSIM~\cite{ssim}, and assess quality with DOVER~\cite{dover} and text-video alignment with CLIP~\cite{clip}.
A video is \emph{broken} when its LPIPS exceeds 0.5.
The comparison between methods does not depend on this 0.5 cutoff (Sup.~\cref{supp:broken-definition}).
For controlled comparisons, we calibrate the parameters of each baseline for 12 target sparsities from 80\% to 99\% and report the sparsities actually achieved (Sup.~\cref{supp:sparsity-accounting,supp:full-sweep}).
The baseline calibration is performed using 3 prompts that are disjoint from \motion.

\vspace{-0.4em}
\subsection{Existing methods have a knee}
\label{sec:knee-exists}

\cref{fig:teaser-curve,fig:broken} show the main observation.
\solattn's mean LPIPS rises from 0.24 at 93.9\% to 0.59 at 95.5\%, and it breaks 31\% of the videos at 94.4\% and 69\% at 96.8\%.
Beyond 97\%, LPIPS improves to 0.47 at 99\%, while DOVER technical quality falls from 13.6 at 97\% to 8.8 at 99\%, against 31--35 for \method (Sup.~\cref{supp:full-sweep}).
\sparge degrades earlier and more steadily, and breaks 79\% of the videos at 97\% and 99\% of them at 99\%.
The official implementation of \svgtwo~\cite{svg2} keeps at least 10\% of the key clusters, so its sparsity is at most 88.7\%.
This minimum hides a knee: when we lower this minimum and recalibrate top-$p$, \svgtwo breaks 3 of 20 videos at 97\% sparsity and all 20 at 99\% (Sup.~\cref{supp:svg2-relaxed}).

\emph{Failure varies substantially across prompts.}
At 95\% sparsity, the LPIPS of \solattn ranges from 0.09 to 0.89 across prompts.
The knee also appears in five further settings: on HunyuanVideo~\cite{hunyuanvideo}, on randomly drawn prompts, under a second noise seed, at 720p, and on 20-second videos (\cref{sec:generalize}).
Therefore, calibration on a few prompts does not ensure reliability on unseen prompts.

\vspace{-0.4em}
\subsection{Two causes: starved rows and dropped tails}
\label{sec:causes}

\begin{table}[t]
  \centering
  \small
  \setlength{\tabcolsep}{2.4pt}
  \begin{tabular}{@{}llcccc@{}}
    \toprule
    Router & Tail & 90\% & 95\% & 97\% & 99\% \\
    \midrule
    Thresh.\ (\solattn) & pooled & .142 & .329\,(3) & .493\,(10) & .398\,(6) \\
    Top-$k$ (\sparge) & drop & .187 & .361\,(3) & .551\,(15) & .741\,(20) \\
    Uniform & drop & .197 & .407\,(6) & .631\,(18) & .762\,(20) \\
    \midrule
    Top-$k$ (\sparge) & pooled & .131 & .170 & .196 & .252 \\
    Threshold + floor & pooled & .131 & .167 & .198 & .252 \\
    Uniform & pooled & .134 & .165 & .193 & .238 \\
    \midrule
    Top-$k$ (\sparge) & anchored & .112 & .138 & .158 & .204 \\
    Threshold + floor & anchored & \textbf{.109} & .132 & .155 & .224 \\
    Uniform (\method) & anchored & \textbf{.109} & \textbf{.129} & \textbf{.147} & \textbf{.196} \\
    \bottomrule
  \end{tabular}
  \caption{\textbf{The knee disappears once no row is starved and no tail is dropped, and anchored summaries improve every such router.}
  Mean LPIPS vs.\ dense on 20 \motion prompts (broken videos out of 20 in parentheses).
  \emph{Uniform}: the same number of exact blocks in every row.
  \emph{Floor}: the threshold of \solattn plus a per-row minimum, at the same total budget.}
  \label{tab:causes}
  \vspace{-0.3em}
\end{table}

\cref{tab:causes} separates the effects of routing and tail treatment within the same \solattn kernel.

\textbf{Starved rows.}
\solattn includes a tail approximation but still fails at high sparsity.
Its threshold is relative to the scores of each row, so at high sparsity some rows keep only the mandatory diagonal band.
At 97\% sparsity, 25\% of the rows keep at most 3 exact blocks and account for 41\% of the attention error; at 99\%, they are 79\% of the rows and cause 88\% of the error (Sup.~\cref{supp:starved-rows}).
With a per-row floor at the same total budget, the failures disappear at every sparsity (``Threshold + floor'').

\textbf{Dropped tails.}
The top-$k$ router of \sparge gives every row the same number of blocks, yet it fails too.
Keeping \sparge's block map fixed and adding pooled summaries for skipped blocks lowers LPIPS at 99\% sparsity from 0.741 to 0.252, with no broken videos.
Conversely, the uniform router breaks 18 and 20 of 20 videos at 97\% and 99\% once its skipped blocks are dropped.
\cref{eq:drop} shows that at high sparsity the skipped blocks hold most of the mass, \ie, $1-\gamma$ is close to one.
The large skipped mass amplifies differences between retained and skipped value means.
\emph{Removing either cause alone is not enough; addressing both eliminates failures for all three tested routers in this ablation.}

\vspace{-0.4em}
\subsection{Adaptive budgets offer limited gains}
\label{sec:alloc}

A natural next step is to spend the exact blocks where they matter most.
We test four policies at the same total number of exact blocks: budgets calibrated per denoising step, layer, and head; reallocation at runtime toward the rows with the largest estimated error; row-adaptive floors; and budgets per head (Sup.~\cref{supp:allocation}).
Above 90\% sparsity, none lowers LPIPS by more than 4\% relative to the uniform budget.
Calibrated budgets are 8--9\% worse at 94--96.5\% sparsity.
Thus, the uniform budget is a strong baseline at high sparsity.
\emph{Once starvation is prevented, the tested adaptive budgets offer little gain over uniform allocation; we therefore focus on improving the tail approximation.}

\section{\method}
\label{sec:method}
\vspace{-0.4em}

\method has three components: a uniform per-row budget for exact blocks (\cref{sec:budget}), query-anchored summaries for skipped blocks (\cref{sec:anchor}), and an optional check at runtime that certifies each sparse call (\cref{sec:verify}).
It requires no training, no calibration data, and no tuning beyond the target sparsity.

\vspace{-0.4em}
\subsection{Uniform row budget}
\label{sec:budget}

For a target sparsity $\sigma$, every row of every head computes $k=\lceil(1-\sigma)\,n\rceil$ key blocks exactly (\eg, $k{=}50$ of $n{=}1000$ at 95\%).
We rank the blocks with the pooled score of \solattn, $s\,\bar\vq_{R}^\top\bar\vk_B$, between the mean query of row $R$ and the mean key of block $B$, and always include the diagonal band $|R-B|\le1$.
Every row computes $k$ exact blocks, irrespective of its score distribution.

\vspace{-0.4em}
\subsection{Query-anchored tail summaries}
\label{sec:anchor}

\paragraph{Construction.}
Fix one anchor query $\vr\in\R^d$ per head and attention call; \method uses the mean query of the head, $\vr=\frac1T\sum_i\vq_i$.
For each key block $B$, let $w_j^{\vr}\propto e^{s\,\vr^\top\vk_j}$ ($j\in B$) be the attention of the anchor within the block (and $w^{\vq}$ that of a query $\vq$), and define
\begin{equation}
  \begin{gathered}
  \Ks_B=\textstyle\sum_{j\in B} w_j^{\vr}\vk_j,\qquad
  \Vs_B=\textstyle\sum_{j\in B} w_j^{\vr}\vv_j,\\
  c_B=\log m_B(\vr)-s\,\vr^\top\Ks_B .
  \end{gathered}
  \label{eq:anchor}
\end{equation}
For any query $\vq$ in a row that skips $B$, \method uses
\begin{equation}
  \hat m_B(\vq)=e^{\,s\,\vq^\top\Ks_B+c_B},\qquad \hat{\bm\mu}_B(\vq)=\Vs_B .
  \label{eq:anchor-est}
\end{equation}
Computing this summary costs the same as the pooled one: one dot product with $\Ks_B$ plus the scalar $c_B$.
Each key and value is also read exactly once to build this summary.

\paragraph{Tangent view.}
The log-mass $f_B(\vq)=\log m_B(\vq)$ is a log-sum-exp of functions that are linear in $\vq$, hence convex~\cite{boyd}, with gradient $\nabla f_B(\vr)=s\Ks_B$.
The summary is its first-order expansion around the anchor, $\log\hat m_B(\vq)=f_B(\vr)+\nabla f_B(\vr)^\top(\vq-\vr)$, \ie, the tangent of $f_B$ at $\vr$ (Sup.~\cref{supp:tangent}).
Setting $\vr{=}\bm0$ gives uniform weights, $\Ks_B=\bar\vk_B$, $\Vs_B=\bar\vv_B$, and $c_B=\log|B|$.
Thus, the pooled summary of \solattn is the tangent at the origin.
\emph{Pooled and anchored summaries are two points in one family, and the anchor chooses where the approximation is exact.}
Scaling the anchor to $\lambda\vr$ interpolates between them; we use $\lambda{=}1$ throughout.

\begin{proposition}[Mass sandwich]
\label{prop:sandwich}
For every query $\vq$ and key block $B$, let $\rho_B=\max_{j\in B}\|\vk_j-\Ks_B\|$. Then
\begin{equation}
  \begin{aligned}
  0\;\le\;\log m_B(\vq)-\log\hat m_B(\vq)&\;=\;\mathrm{KL}\bigl(w^{\vr}\,\|\,w^{\vq}\bigr)\\
  &\;\le\;\tfrac{s^2}{2}\,\|\vq-\vr\|^2\rho_B^2 ,
  \end{aligned}
  \label{eq:sandwich}
\end{equation}
with equality on the left at $\vq=\vr$. Moreover, $\|\bm\mu_B(\vq)-\Vs_B\|\le\sqrt{2\,\mathrm{KL}(w^{\vr}\|w^{\vq})}\,\max_{j\in B}\|\vv_j-\Vs_B\|$.
\end{proposition}
\noindent The proof is in Sup.~\cref{supp:mass-proof}; it uses the convexity of $f_B$ and Pinsker's inequality~\cite{coverthomas}.

\cref{prop:sandwich} has three consequences.
(i)~\emph{No overcounting.} A tangent summary never overestimates the mass of a skipped block, so it is never further from the true mass than dropping, which uses $\hat m_B{=}0$.
(ii)~\emph{Locality.} The error is zero at the anchor and grows at most quadratically with $\|\vq-\vr\|$.
(iii)~\emph{Value error follows mass error.} The same divergence controls how far the summary value is from the true block mean.
The upper bound is a worst case and is loose for real activations (Sup.~\cref{supp:output-bound}), so we measure the actual errors in \cref{sec:analysis} and check each call statistically.

\vspace{-0.4em}
\subsection{Runtime verification}
\label{sec:verify}

\begin{algorithm}[t]
  \caption{Certified sparse attention call}
  \label{alg:verify}
  \small
  \begin{algorithmic}[1]
    \Require $Q,K,V,d$; sparsity $\sigma$; tolerance $\tau$; failure rate $\alpha$; error probability $\delta$; probe size $p$; max.\ escalations $E$
    \For{$e=0,\dots,E$}
      \State $k\gets\min\bigl(n,\ \lceil(1-\sigma)n\rceil\cdot2^{e}\bigr)$ \Comment{escalated budget}
      \State $\hat O\gets$ \Call{SparseAnchored}{$Q,K,V,k$} \Comment{\cref{sec:budget,sec:anchor}}
      \State Draw queries $i_1,\dots,i_p$ uniformly at random
      \State $\epsilon_t\gets\|\hat\vo_{i_t}-\vo_{i_t}\|/\|\vo_{i_t}\|$ with exact $\vo_{i_t}$
      \State $X\gets|\{t:\epsilon_t>\tau\}|$
      \If{$\mathrm{CP}^{+}_{\delta}(X,p)\le\alpha$} \Return $\hat O$ \Comment{certified}
      \EndIf
    \EndFor
    \State \Return dense attention $\mathrm{softmax}(\frac{QK^\top}{\sqrt{d}})V$
  \end{algorithmic}
\end{algorithm}

The knee is abrupt and its location varies with the prompt, so a deployed system needs to know when a particular call fails.
\cref{alg:verify} computes exact attention for $p{=}64$ random queries of a call (0.1\% of its queries), counts the queries whose relative error exceeds a tolerance $\tau$, and computes the Clopper--Pearson upper confidence bound $\mathrm{CP}^{+}_{\delta}(X,p)$~\cite{clopperpearson} on the fraction of failing queries.
If the bound exceeds $\alpha$, \method doubles the budget and checks again, and it falls back to dense attention after $E{=}3$ escalations.
Because the probe queries are drawn independently of the routing, an attempt in which more than a fraction $\alpha$ of the queries have an error above $\tau$ is accepted with probability at most $\delta$, so such a call is returned with probability at most $(E{+}1)\delta$.
The guarantee is per call and holds for any router and tail rule, so the same check applies to the baselines.
We use $\delta{=}0.01$, $\tau{=}0.4$, and $\alpha{=}0.2$, set on the calibration prompts.

\vspace{-0.4em}
\subsection{Kernel}
\label{sec:kernel}

We implement \method as a CUDA kernel in the style of FlashAttention-2~\cite{flashattention2}.
Each work item is one row of one head and runs one online softmax~\cite{onlinesoftmax} over the anchored summaries, masked where a block is exact for this row, and then over the $k$ exact blocks of the row.
Because every row computes the same number of exact blocks over a sorted list, work items that run together reuse the same key and value tiles from the GPU cache.
Hence, \emph{the uniform budget helps speed as well as robustness}.

\vspace{-0.4em}
\section{Experiments}
\label{sec:experiments}
\vspace{-0.4em}

\vspace{-0.4em}
\subsection{Setup}
\label{sec:setup}
Unless stated otherwise, \method runs without the runtime check of \cref{sec:verify}; \cref{sec:exp-verify} evaluates the check separately.
We use the protocol of \cref{sec:knee}: \wan, 10-second videos, all 100 \motion prompts, and 12 sparse-stage sparsities from 80\% to 99\%.
We generate sparse videos for \method, the uniform budget, \solattn, \sparge, and \svgtwo.
We run each baseline with the kernel of its authors and calibrate its parameters on the 3 calibration prompts, using measured sparsity only and never video quality.
\emph{Uniform} is the router of \cref{sec:budget} with pooled summaries, \ie, \method without the anchor; the two share the same budget at every target.
Under our protocol, the released settings of \solattn and \sparge yield 77\% and 50\% sparsity, respectively, while \svgtwo reaches at most 88.7\% with its official settings.
\motion includes 23 prompts that we used while developing \method, so we also report the other 77 separately in~\cref{sec:main}.
All runs use NVIDIA A40 GPUs.
Sup.~\cref{supp:setup} contains more setup details.

\vspace{-0.4em}
\subsection{Main results}
\label{sec:main}

\begin{table*}[t]
  \centering
  \small
  \setlength{\tabcolsep}{2.75pt}
  \begin{tabular}{@{}l ccc ccc ccc ccc ccc@{}}
    \toprule
    & \multicolumn{3}{c}{85\%} & \multicolumn{3}{c}{90\%} & \multicolumn{3}{c}{95\%} & \multicolumn{3}{c}{97\%} & \multicolumn{3}{c}{99\%} \\
    \cmidrule(lr){2-4}\cmidrule(lr){5-7}\cmidrule(lr){8-10}\cmidrule(lr){11-13}\cmidrule(l){14-16}
    Method & LPIPS$\downarrow$ & PSNR$\uparrow$ & Br.$\downarrow$ & LPIPS$\downarrow$ & PSNR$\uparrow$ & Br.$\downarrow$ & LPIPS$\downarrow$ & PSNR$\uparrow$ & Br.$\downarrow$ & LPIPS$\downarrow$ & PSNR$\uparrow$ & Br.$\downarrow$ & LPIPS$\downarrow$ & PSNR$\uparrow$ & Br.$\downarrow$ \\
    \midrule
    \svgtwo~\cite{svg2}$^\ddagger$ & .138 & 28.65 & 0 & .160 & 28.00 & 0 & \textit{.253} & \textit{27.51} & \textit{0} & \textit{.354} & \textit{25.50} & \textit{15} & \textit{.737} & \textit{21.02} & \textit{100} \\
    \sparge~\cite{spargeattn} & .178 & 27.57 & 0 & .230 & 26.48 & 0 & .413 & 23.45 & 27 & .573 & 21.39 & 79 & .749 & 18.22 & 99 \\
    \solattn~\cite{solattn}$^\dagger$ & .137 & 28.59 & 0 & .167 & 27.92 & 0 & .413 & 24.32 & 31 & .579 & 20.96 & 69 & .465 & 21.79 & 42 \\
    Uniform budget & .147 & 28.32 & 0 & .168 & 27.72 & 0 & .196 & 26.97 & 0 & .223 & 26.43 & 0 & .281 & 25.16 & 5 \\
    \textbf{\method (ours)} & \textbf{.122} & \textbf{28.93} & \textbf{0} & \textbf{.135} & \textbf{28.45} & \textbf{0} & \textbf{.160} & \textbf{27.75} & \textbf{0} & \textbf{.184} & \textbf{27.06} & \textbf{0} & \textbf{.248} & \textbf{25.33} & \textbf{2} \\
    \bottomrule
  \end{tabular}
  \caption{\textbf{Fidelity to dense generation on \motion with \wan}, by sparse-stage attention sparsity.
  Br.: percentage of broken videos (LPIPS${}>0.5$); 100 prompts per cell.
  $^\dagger$\solattn's threshold reaches 85.3, 90.4, 94.4, 96.8, and 99.0\% sparsity at these targets.
  $^\ddagger$\svgtwo reaches 85.5\% at the 85\% target and at most 88.7\% (shown in the 90\% column); its official recipe cannot run at higher sparsity, and the cells in italics lower its minimum share of key clusters (\cref{sec:knee-exists}).
  Sup.~\cref{supp:full-sweep} reports all 12 sparsities with SSIM, DOVER, and CLIP.}
  \label{tab:main}
  \vspace{-0.5em}
\end{table*}

\begin{figure}[t]
  \centering
  \includegraphics[width=\linewidth]{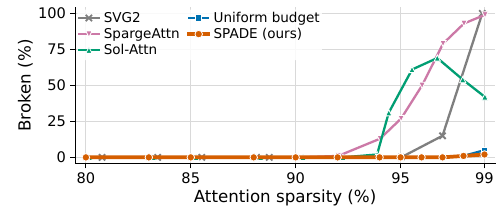}
  \vspace{-0.5em}
  \caption{\textbf{Broken videos against sparsity} (LPIPS${}>0.5$; \wan, 100 \motion prompts). At 98\% and 99\%, \method breaks 1 and 2 videos; uniform, 1 and 5.}
  \label{fig:broken}
  \vspace{-0.5em}
\end{figure}

\begin{figure}[t]
  \centering
  \includegraphics[width=\linewidth]{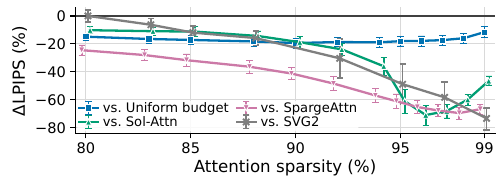}
  \vspace{-0.5em}
  \caption{\textbf{Paired LPIPS change of \method} relative to each baseline on the same prompts. Negative favors \method; the 95\% confidence intervals, obtained by paired bootstrap resampling~\cite{efron} of prompts, all lie below zero except against \svgtwo at 80\%, where the two tie. \svgtwo above 88.7\% uses relaxed settings (20 prompts).}
  \label{fig:paired}
  \vspace{-0.5em}
\end{figure}

\cref{tab:main,fig:broken,fig:paired} summarize the sweep.
\emph{From 83\% sparsity upward, \method has the lowest LPIPS of all methods at every sparsity.}

\textbf{Against the uniform budget}, which shares its router and budget, \method lowers LPIPS by 12--19\% at all 12 levels and has the lower LPIPS on 74--93 of the 100 prompts at each level.
SSIM improves on at least 96 of 100 prompts at every level.
PSNR improves by 0.5--0.8\,dB up to 98\% sparsity and by 0.17\,dB at 99\%.

\textbf{Against the baselines}, the gap to \solattn is 10\% at 80\% sparsity and grows to 47--71\% past its knee, and the gap to \sparge is 25--70\%.
From 95\% sparsity upward, \method has a lower LPIPS than both on every one of the 100 prompts.
It breaks 0, 1, and 2 of 100 videos at 97\%, 98\%, and 99\% sparsity, where the uniform budget breaks 0, 1, and 5.
\svgtwo, the strongest baseline at moderate sparsity, ties \method at 80\%; \method is 6--16\% below it in LPIPS from 83\% to 88.7\% and 30--73\% below it from 92\% to 99\%.

\textbf{The comparison is robust} (Sup.~\cref{supp:development-prompts,supp:fidelity-metrics,supp:author-settings}).
On the 77 prompts that played no part in development, \method lowers LPIPS by 11--20\% against the uniform budget and by 11--71\% against \solattn and \sparge.
Under DISTS~\cite{dists}, LPIPS-VGG, FVD~\cite{fvd}, and a measure of temporal consistency~\cite{warperror,raft}, \method is closer to dense generation than \solattn and \sparge at every sparsity we scored; against the uniform budget, it is closer under LPIPS-VGG at every sparsity and under DISTS and FVD up to 97\% (more in Sup.~\cref{supp:fidelity-metrics}).
At the sparsity of each baseline's released setting, \method also has the lower LPIPS (0.117 against 0.138 for \solattn at 77\%, and 0.086 against 0.111 for \sparge at 50\%).

\textbf{Reference-free quality.}
The DOVER technical score (higher is better) of \method is within $\sim$1 point of the uniform budget up to 97\% sparsity and 20--29 points above \solattn and \sparge at 97--99\%.
We use LPIPS as the primary metric because reference-free scores do not penalize a video that diverges from its dense counterpart.
The VBench~\cite{vbench} average even ranks \solattn at 97\% sparsity, with 69\% of its videos broken, above dense generation (Sup.~\cref{sec:details}), so these scores are unreliable at high sparsity.

\vspace{-0.4em}
\subsection{Other models, prompts, seeds, and video shapes}
\label{sec:generalize}

\begin{table*}[t]
  \centering
  \small
  \setlength{\tabcolsep}{2.1pt}
  \begin{tabular}{@{}l cccc cccc cccc cccc cccc@{}}
    \toprule
    & \multicolumn{4}{c}{HunyuanVideo (50)} & \multicolumn{4}{c}{Random prompts (30)} & \multicolumn{4}{c}{Second seed (30)} & \multicolumn{4}{c}{20-second videos (10)} & \multicolumn{4}{c}{720p (10)} \\
    \cmidrule(lr){2-5}\cmidrule(lr){6-9}\cmidrule(lr){10-13}\cmidrule(lr){14-17}\cmidrule(l){18-21}
    & \multicolumn{2}{c}{97\%} & \multicolumn{2}{c}{99\%} & \multicolumn{2}{c}{95\%} & \multicolumn{2}{c}{97\%} & \multicolumn{2}{c}{95\%} & \multicolumn{2}{c}{97\%} & \multicolumn{2}{c}{97\%} & \multicolumn{2}{c}{99\%} & \multicolumn{2}{c}{97\%} & \multicolumn{2}{c}{99\%} \\
    Method & LP. & Br. & LP. & Br. & LP. & Br. & LP. & Br. & LP. & Br. & LP. & Br. & LP. & Br. & LP. & Br. & LP. & Br. & LP. & Br. \\
    \midrule
    \sparge & .363 & 12 & .460 & 40 & .400 & 27 & .552 & 67 & .449 & 37 & .583 & 73 & .185 & 0 & .698 & 90 & .403 & 10 & .610 & 90 \\
    \solattn & .408 & 12 & .929 & 100 & .598 & 70 & .668 & 87 & .349 & 17 & .617 & 77 & .581 & 60 & .354 & 10 & .776 & 100 & .741 & 100 \\
    Uniform budget & .307 & 0 & .409 & 16 & .162 & 0 & .190 & 0 & .253 & 0 & .293 & 7 & .130 & 0 & .169 & 0 & .331 & 0 & .398 & 0 \\
    \textbf{\method (ours)} & \textbf{.276} & \textbf{0} & \textbf{.349} & \textbf{8} & \textbf{.141} & \textbf{0} & \textbf{.164} & \textbf{0} & \textbf{.193} & \textbf{0} & \textbf{.220} & \textbf{0} & \textbf{.112} & \textbf{0} & \textbf{.133} & \textbf{0} & \textbf{.322} & \textbf{0} & \textbf{.375} & \textbf{0} \\
    \bottomrule
  \end{tabular}
  \caption{\textbf{The knee and the gain of \method in five further settings}, each of which changes one factor of the main protocol (number of prompts in parentheses).
  LP.: mean LPIPS vs.\ the dense video of the same prompt and seed; Br.: broken videos (\%).
  Random prompts: drawn from all VBench dimensions. 20-second videos: 321 frames. 720p: 81 frames at 720$\times$1280.
  The last four settings use \wan.}
  \label{tab:general}
  \vspace{-0.5em}
\end{table*}

\cref{tab:general} repeats the comparison in five settings, each of which changes one factor (full tables in Sup.~\cref{supp:generalize}).
\emph{The knee appears in every setting, and \method has the lowest LPIPS in every column and breaks no more videos than any other method.}

\textbf{A second model.}
On HunyuanVideo~\cite{hunyuanvideo}, we sparsify pairs of video tokens and keep pairs with a text token exact for all methods.
The knee is about two points higher than on \wan: \solattn breaks 12\% of the videos at 97\% sparsity and all of them at 99\%.
\method is 10--17\% below the uniform budget in LPIPS (37 to 46 of 50 prompts) and 15--62\% below \solattn.

\textbf{Other prompts and seeds.}
On 30 VBench prompts drawn at random, with no selection for motion, the baselines break 67--87\% of the videos at 97\% sparsity while \method breaks none.
\method is 13--14\% below the uniform budget; the gain grows with the motion in the video and is 17--18\% on \motion.
Under a second noise seed, \method again breaks no video.
The seed changes which videos a baseline breaks: at 97\% sparsity, 14 of the 30 \solattn videos break under one seed but not the other.

\textbf{Longer and larger videos.}
On 20-second videos and at 720p, \method breaks no video even at 99\% sparsity, where \sparge breaks 90\% of its videos.

\textbf{Where is the margin smaller?}
On HunyuanVideo, \method and the uniform budget break 8\% and 16\% of the videos at 99\% sparsity, respectively.
At 720p, \method lowers LPIPS by only 3--8\% relative to the uniform budget, and on HunyuanVideo and at 720p the uniform budget has marginally higher DOVER scores.

\vspace{-0.4em}
\subsection{Analysis and ablations}
\label{sec:analysis}

\textbf{Why does the anchor help?}
We record queries, keys, and values from Wan2.1-T2V-1.3B and compare tail rules at identical exact blocks (Sup.~\cref{supp:analysis}).
First, the skipped blocks carry most of the mass at high sparsity (69\% at 95\%), so the tail rule decides the output.
Second, over 19.5 million (query, block) pairs, every summary underestimates the block mass, as \cref{prop:sandwich} predicts.
Third, anchoring at the mean query lowers the output error of pooled summaries at every sparsity, by 8--25\%.
The same holds on \wan: at fixed routing, anchoring lowers the error of an attention call by 25\%, 19\%, 15\%, and 8\% at 90\%, 95\%, 97\%, and 99\% sparsity.
A large error remains because queries are spread out: the median distance of a query from the anchor is 0.84 times its norm.

\textbf{Ablations}\label{sec:ablation} (Sup.~\cref{supp:ablation}).
Moving the anchor from the origin to the mean query helps monotonically (LPIPS 0.225, 0.195, and 0.174 for $\lambda{=}0$, $0.5$, and $1$ at 95\% sparsity); $\lambda{=}1.5$ helps further at 95\% (0.163) and not at 99\%, so we keep $\lambda{=}1$, which needs no tuning.
One anchor per row lowers LPIPS by 8\% at 99\% sparsity but makes a call $5.3\times$ slower in our implementation.
Removing the forced diagonal band leaves LPIPS unchanged in our ablations; we retain it for comparability with \solattn.
Using anchored mass for block selection increases LPIPS relative to pooled-score ranking, supporting our choice to use anchoring only for skipped-block summaries.

\textbf{Other routers.}\label{sec:plug}
The anchored summary changes only how skipped blocks enter the softmax, so it applies to other routers.
On the top-$k$ map of \sparge and on the threshold router with a floor, it lowers LPIPS relative to pooled summaries at every sparsity, by 14--19\% and 11--22\% (\cref{tab:causes}).
It does not rescue the threshold of \solattn without a floor: there it helps up to 90\% sparsity and is worse from 97\% upward, even at matched sparsity (0.669 against 0.493 at 97\%; Sup.~\cref{supp:plug}).
Therefore, \emph{a better tail fixes only dropped tails, and only a per-row minimum can fix starved rows.}

\vspace{-0.4em}
\subsection{Runtime verification}
\label{sec:exp-verify}

\begin{table}[t]
  \centering
  \small
  \setlength{\tabcolsep}{2.6pt}
  \begin{tabular}{@{}lcccccc@{}}
    \toprule
    Method @ 97\% & Br.\,$\downarrow$ & LPIPS\,$\downarrow$ & Escal. & Dense & Work & Time \\
    \midrule
    \solattn & 69 & .579 & -- & -- & 3.3 & -- \\
    \ \ + verification & 3 & .253 & 87.5 & 4.3 & 23.9 & +36.4 \\
    \sparge & 79 & .573 & -- & -- & 3.0 & -- \\
    \ \ + verification & 11 & .351 & 69.7 & 1.7 & 17.3 & +13.7 \\
    \method & \textbf{0} & .184 & -- & -- & 3.0 & -- \\
    \ \ + verification & \textbf{0} & \textbf{.170} & 24.7 & 0.0 & 5.2 & +4.5 \\
    \bottomrule
  \end{tabular}
  \caption{\textbf{Certified calls (\cref{alg:verify}) at 97\% sparsity}, paired over all 100 \motion prompts.
  Br.: broken videos (\%); Escal.: sparse calls escalated at least once (\%); Dense: calls that fall back to dense attention (\%); Work: exact attention computed over all attempts, as a percentage of dense attention; Time: change in generation time (\%).
  $\tau{=}0.4$, $\alpha{=}0.2$, $p{=}64$, $\delta{=}0.01$, $E{=}3$.}
  \label{tab:verify}
  \vspace{-0.4em}
\end{table}

\cref{tab:verify} applies \cref{alg:verify} to each method at 97\% sparsity.
An attempt with more than 20\% of its queries above a relative error of 0.4 is accepted with probability at most 1\%.
The criterion targets failure, not small errors.

\textbf{The check prevents most failures.}
With it, the share of broken videos falls from 69\% to 3\% for \solattn and from 79\% to 11\% for \sparge.

\textbf{The check is cheap only when the method is reliable.}
The baselines escalate 70--88\% of their calls and compute 17--24\% of dense attention, which adds 14--36\% to the generation time.
We find that running them at a lower sparsity is cheaper and yields lower LPIPS against dense generation (Sup.~\cref{supp:exp-verify}).
\method escalates 25\% of its calls, never falls back to dense attention, and takes 4.5\% longer.

\textbf{The check rescues \method where it breaks.}
\method breaks videos at 98--99\% sparsity (3 videos in the sweep) and without the dense warmup.
With the check, all 3 of these videos are intact, at 9--16\% more generation time, and without warmup 5 of the 7 broken videos are rescued.

\textbf{The certificate holds.}
We compare the check with exact attention on 4{,}096 further queries per call.
Of the calls that the check accepts, at most 0.08\% violate the certified bound, for all three methods on the calibration prompts and for \method on 10 held-out prompts (Sup.~\cref{supp:check-audit}).

\vspace{-0.4em}
\subsection{Runtime}
\label{sec:runtime}

\begin{table}[t]
  \centering
  \small
  \setlength{\tabcolsep}{4pt}
  \begin{tabular}{@{}lccccc@{}}
    \toprule
    & \multicolumn{3}{c}{Time per call (ms) $\downarrow$} & \multicolumn{2}{c}{Speedup of ours vs.} \\
    \cmidrule(lr){2-4}\cmidrule(l){5-6}
    Sparsity & \solattn & Uniform & Ours & dense & \solattn \\
    \midrule
    80\% & 406 & 404 & \textbf{212} & 3.7$\times$ & 1.9$\times$ \\
90\% & 224 & 226 & \textbf{117} & 6.8$\times$ & 1.9$\times$ \\
95\% & 134 & 137 & \textbf{70} & 11.4$\times$ & 1.9$\times$ \\
97\% & 97 & 103 & \textbf{51} & 15.6$\times$ & 1.9$\times$ \\
99\% & 61 & 69 & \textbf{29} & 27.0$\times$ & 2.1$\times$ \\
\bottomrule

  \end{tabular}
  \caption{\textbf{One self-attention call} of \wan (40 heads, 63{,}960 tokens) on idle NVIDIA A40 GPUs; median over 3 GPUs. Dense attention takes 789\,ms.
  Every method computes the same share of the attention.
  \solattn and the uniform budget run the Triton~\cite{triton} reference kernel of \solattn; Ours: \method.}
  \label{tab:kernel}
  \vspace{-0.5em}
\end{table}

\begin{figure}[t]
  \centering
  \includegraphics[width=\linewidth]{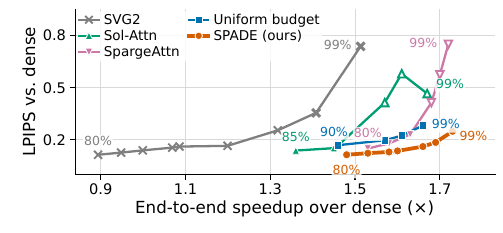}
  \vspace{-0.5em}
  \caption{\textbf{Speed against fidelity on \wan.} End-to-end speedup (5 prompts) vs.\ mean LPIPS (100 \motion prompts), both relative to dense generation. Sparsity increases rightward; hollow markers: ${}>5\%$ broken videos; labels: lowest and highest timed sparsity. No baseline setting is both faster and yields lower LPIPS than \method.}
  \label{fig:pareto}
  \vspace{-0.5em}
\end{figure}

\textbf{One attention call.}
The kernel of \method is 11.4$\times$ faster than dense attention at 95\% sparsity and 27.0$\times$ faster at 99\% (\cref{tab:kernel}).
It is 1.9--2.1$\times$ faster than the reference kernel of \solattn at every sparsity, although both compute the same exact blocks and the same number of summaries.
Sup.~\cref{supp:runtime} has the full kernel table with \sparge and \svgtwo.
Our kernel needs the least memory beyond its inputs (0.72\,GB per call, against 2.66\,GB for \solattn and 2.05\,GB for \sparge; see Sup.~\cref{supp:kernel-memory}).

\textbf{End to end.}
\method is $1.60$--$1.73\times$ faster than dense generation from 90\% to 99\% sparsity, against $1.46$--$1.67\times$ for \solattn.
The gap between methods is small because sparse-stage self-attention is only 43\% of the dense generation time: even a free attention call would give $1.76\times$.
The share and the speedup grow with the number of tokens and with the model: \method is $2.05$--$2.17\times$ faster on 20-second videos and $2.46$--$2.50\times$ faster on HunyuanVideo, where attention is 80\% of the time.

\textbf{Speed at equal fidelity.}
A user picks the fastest setting that is good enough, so \cref{fig:pareto} plots speedup against LPIPS for every setting we timed.
No baseline setting is both faster and yields lower LPIPS than a setting of \method.
The fastest \solattn setting with an LPIPS no higher than \method at 95\% sparsity is 14\% slower, and the fastest such \sparge setting is 8\% slower; at 97\%, they are 16\% and 7\% slower, respectively.

\textbf{Warmup and caching.}
Halving the dense warmup to 2 steps makes \method $1.81\times$ faster at 95\% sparsity, with no broken video but an LPIPS of 0.208 instead of 0.129.
Removing the warmup breaks videos for every method.
Combining \method with TeaCache yields a $4.20\times$ speedup over dense generation without caching. Compared with TeaCache alone, the combination is $1.53\times$ faster and reduces LPIPS from 0.340 to 0.270 (Sup.~\cref{supp:step-caching}).
\vspace{-0.4em}
\section{Conclusion}
\label{sec:conclusion}
\vspace{-0.5em}

Training-free sparse attention for video DiTs can fail abruptly at prompt-dependent sparsity thresholds.
We trace these failures to starved rows and dropped tails, and reduce them with a uniform per-row budget and skipped-block summaries.
Above 90\% sparsity, our experiments show that tail approximation matters more for fidelity than budget allocation.
\method matches block mass and mean value at the mean query without overestimating mass elsewhere.
It lowers LPIPS against the uniform budget and other baselines at every tested sparsity, with gains across experiments spanning two models, seeds, resolutions, and video lengths.
These findings make tail approximation a central design choice and motivate sparsity sweeps that report failure rates.
\section*{LLM Usage Statement}
We used LLM-based assistants (Claude, ChatGPT) for manuscript writing and editing, figure preparation, code editing, and identifying related work.
They were not used to develop the research ideas or methodology, design or conduct experiments, generate data, or interpret results.
The authors designed the method and experiments, ran all experiments, and verified every claim, number, and citation in the paper.
The authors reviewed all AI/LLM-assisted content and take full responsibility for the manuscript.
{
    \small
    \bibliographystyle{ieeenat_fullname}
    \bibliography{main}
}

\clearpage
\setcounter{page}{1}
\maketitlesupplementary
\appendix
\noindent Section, equation, figure, and table numbers continue those of the main paper, and citations refer to its reference list.

\section{Proofs}
\label{sec:proofs}

\subsection{Mass-sandwich proof}
\label{supp:mass-proof}

\paragraph{Notation.}
Fix a key block $B$ with keys $\{\vk_j\}_{j\in B}$ and values $\{\vv_j\}_{j\in B}$, scale $s$, and anchor $\vr$.
Let $f(\vq)=\log\sum_{j\in B}e^{s\vq^\top\vk_j}$ and $w^{\vq}_j=e^{s\vq^\top\vk_j-f(\vq)}$.
Then $\Ks=\sum_j w^{\vr}_j\vk_j$, $\Vs=\sum_j w^{\vr}_j\vv_j$, and $\log\hat m(\vq)=f(\vr)+s(\vq-\vr)^\top\Ks$, which equals $s\vq^\top\Ks+c_B$ with $c_B$ from \cref{eq:anchor}.

\paragraph{Proof of \cref{prop:sandwich}.}
\emph{Gap equals KL.}
By definition,
\begin{align*}
\mathrm{KL}(w^{\vr}\|w^{\vq})
&=\textstyle\sum_j w^{\vr}_j\bigl[s(\vr-\vq)^\top\vk_j+f(\vq)-f(\vr)\bigr]\\
&=f(\vq)-f(\vr)-s(\vq-\vr)^\top\Ks\\
&=\log m_B(\vq)-\log\hat m_B(\vq).
\end{align*}
Non-negativity of the KL divergence gives the lower bound, with equality if and only if $w^{\vq}=w^{\vr}$, in particular at $\vq=\vr$.
\emph{Upper bound.}
The Hessian of $f$ is $\nabla^2 f(\bm x)=s^2\,\mathrm{Cov}_{w^{\bm x}}(\vk)$.
For a unit vector $\bm u$, $\bm u^\top\mathrm{Cov}_{w}(\vk)\bm u=\mathrm{Var}_{w}(\bm u^\top\vk)\le\E_{w}[(\bm u^\top(\vk-\Ks))^2]\le\rho_B^2$ for every distribution $w$ on $B$, because the variance is at most the second moment about any point.
Taylor's theorem with the mean-value form of the remainder then gives $f(\vq)\le f(\vr)+\nabla f(\vr)^\top(\vq-\vr)+\tfrac{s^2}{2}\rho_B^2\|\vq-\vr\|^2$, and $\nabla f(\vr)=s\Ks$.
\emph{Values.}
$\bm\mu_B(\vq)-\Vs=\sum_j(w^{\vq}_j-w^{\vr}_j)(\vv_j-\Vs)$, so its norm is at most $\|w^{\vq}-w^{\vr}\|_1\max_j\|\vv_j-\Vs\|$, and Pinsker's inequality gives $\|w^{\vq}-w^{\vr}\|_1\le\sqrt{2\,\mathrm{KL}(w^{\vr}\|w^{\vq})}$. \hfill$\square$

\subsection{A deterministic output bound}
\label{supp:output-bound}
Let $\mathcal{A}$ and $\mathcal{S}$ be the exact and skipped blocks of a query $\vq$, $\delta_B=\log m_B-\log\hat m_B\in[0,\eta_B]$ with $\eta_B=\tfrac{s^2}{2}\|\vq-\vr\|^2\rho_B^2$, $\hat\pi_B=\hat m_B/\hat Z$ the block weights used by \cref{eq:sparse} ($\hat m_B=m_B$ on $\mathcal{A}$), and $\pi_B=m_B/Z$ the exact weights.
\begin{proposition}
\label{prop:output}
With $V_{\max}=\max_j\|\vv_j\|$ and $\rho^V_B=\max_{j\in B}\|\vv_j-\Vs_B\|$,
\[
\|\vo(\vq)-\hat\vo(\vq)\|\le\sum_{B\in\mathcal{S}}\hat\pi_B\Bigl[2V_{\max}\bigl(e^{\eta_B}-1\bigr)+e^{\eta_B}\sqrt{2\eta_B}\,\rho^V_B\Bigr].
\]
\end{proposition}
\noindent\emph{Proof.}
Write $\vo-\hat\vo=\sum_B(\pi_B-\hat\pi_B)\bm\nu_B+\sum_{B\in\mathcal{S}}\pi_B(\bm\mu_B-\Vs_B)$, where $\bm\nu_B$ is the exact block mean on $\mathcal{A}$ and $\Vs_B$ on $\mathcal{S}$.
Since $\hat Z\le Z$, every $B\in\mathcal{A}$ has $\hat\pi_B\ge\pi_B$, and every $B\in\mathcal{S}$ has $\hat\pi_B-\pi_B\le\hat m_B(1/\hat Z-1/Z)$.
Summing the positive parts gives $\mathrm{TV}(\pi,\hat\pi)\le1-\hat Z/Z\le(Z-\hat Z)/\hat Z=\sum_{B\in\mathcal{S}}\hat\pi_B(e^{\delta_B}-1)$.
The first sum is at most $2\,\mathrm{TV}(\pi,\hat\pi)V_{\max}$.
For the second, $\pi_B\le\hat\pi_Be^{\delta_B}$, and \cref{prop:sandwich} bounds $\|\bm\mu_B-\Vs_B\|$. \hfill$\square$

The bound is valid but loose: $\rho_B$ is a worst case over directions, and on synthetic Gaussian activations the bound exceeds the output norm by orders of magnitude even when the true error is below 1\%.
We verified \cref{prop:sandwich,prop:output} numerically on random inputs with no violations, and verified the lower bound of \cref{prop:sandwich} on 19.5 million real (query, block) pairs (\cref{sec:analysis}).

\subsection{Tangent view}
\label{supp:tangent}
\begin{figure}[t]
  \centering
  \includegraphics[width=\linewidth]{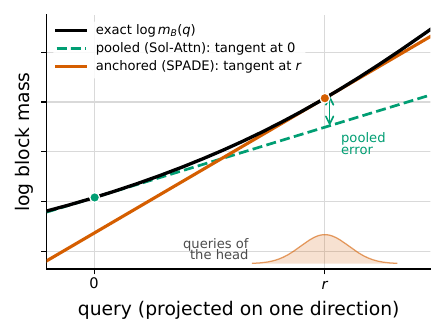}
  \caption{\textbf{Skipped-block summaries are tangents of a convex function.}
  The log-mass $\log m_B(\vq)$ of a key block is convex in the query.
  The pooled key of \solattn~\cite{solattn} is its tangent at $\vq{=}\bm 0$; \method uses the tangent at the mean query $\vr$.
  Both lie below the curve, so neither overestimates the mass, but the anchored tangent is exact at $\vr$ and stays close where the queries of the head lie (shaded curve: their distribution along this direction, centered at $\vr$), where the pooled tangent underestimates the mass (arrow).
  One-dimensional illustration with synthetic keys.}
  \label{fig:tangent}
\end{figure}

\cref{fig:tangent} illustrates the tangent view of \cref{sec:anchor} in one dimension.

\subsection{Runtime verification: details}
\label{supp:verification-details}
Certifying each query row, as vAttention~\cite{vattention} does for language models, requires sampling a large part of the tail: on \wan, row-level $(\epsilon,\delta)$ certificates require 27--96\% attention density (\cref{supp:row-certificates}).
\method instead certifies each \emph{call}.
\cref{alg:verify} computes exact attention for $p{=}64$ random query rows (0.1\% of the rows, drawn afresh for every attempt), counts the rows whose relative error exceeds $\tau$, and bounds the fraction of failing rows with the Clopper--Pearson upper bound $\mathrm{CP}^{+}_{\delta}(X,p)$~\cite{clopperpearson}.
If the bound exceeds $\alpha$, \method doubles the budget and checks again, and falls back to dense attention after $E{=}3$ escalations.
Because the probe rows are drawn independently of the routing, an attempt in which more than a fraction $\alpha$ of the rows have an error above $\tau$ passes the test with probability at most $\delta$, so such a call is returned with probability at most $(E{+}1)\delta$.
The guarantee is per call, not per video, and holds for any router and tail rule.
We use $\delta{=}0.01$ and set $\tau{=}0.4$ and $\alpha{=}0.2$ on the 3 calibration prompts (\cref{supp:check-calibration}).
With $p{=}64$, the bound is 0.07 even when no probe row fails, so smaller values of $\alpha$ need more probe rows.

\subsection{Kernel: details}
\label{supp:kernel-details}
We implement \method as a CUDA kernel in the style of FlashAttention-2~\cite{flashattention2}.
Each work item is one block of 64 queries of one head and runs one online softmax per query row over two streams of 64-row tiles: first the anchored summaries $\Ks_B,\Vs_B$ with their biases $c_B$, masked where a block is exact for this row, then the $k$ exact key blocks of the row.
Two further kernels build the summaries of \cref{eq:anchor} and select the exact blocks of every row from the pooled scores, so a call needs no dense intermediate.
Because every row computes the same number of exact blocks over a sorted list, work items that run together sweep the key range together and reuse the same key and value tiles from the GPU cache; the uniform budget therefore helps speed as well as robustness.

\section{Experimental Details}
\label{sec:details}

\subsection{Prompts, baselines, and implementation}
\label{supp:setup}

\paragraph{Prompts.}
\motion takes the human-action and subject-consistency (dynamic) prompts of VBench~\cite{vbench}, removes static prompts by hand, and draws 100 prompts with a fixed seed.
The calibration prompts come from VBench's camera-motion category and are disjoint from \motion.
We reuse one set of prompt embeddings and dense references for all methods.

\paragraph{Baselines.}
We run each baseline with its authors' kernel.
\textbf{\solattn}~\cite{solattn}: Triton reference kernel, native threshold $\tau$ calibrated per target.
\textbf{\sparge}~\cite{spargeattn}: SageAttention2-based CUDA top-$k$ kernel~\cite{sageattention2}, similarity threshold $-0.1$, PV threshold 50, top-$k$ fraction calibrated per target.
\textbf{\svgtwo}~\cite{svg2}: the official recipe for \wan (\cref{supp:sparsity-accounting}), which keeps at least 10\% of the key clusters and so reaches at most 88.7\% sparsity; above this limit we lower the minimum (\cref{supp:svg2-relaxed}), which gives the italic cells of \cref{tab:main}.
\textbf{Uniform}: the router of \cref{sec:budget} with \solattn's pooled summaries, \ie, \method without the anchor.
We calibrate each knob on the 3 calibration prompts for at most 4 rounds, using measured sparsity only and never video quality.
The settings that the authors of \solattn and \sparge release run at 77\% and 50\% sparsity in our protocol and break no video (\cref{supp:author-settings}), so the low end of our sweep covers the regime these methods were designed for.
\method and the uniform budget compute the same number of exact blocks at every target and differ only in the summaries.

\subsection{Sparsity accounting}
\label{supp:sparsity-accounting}
For \method and the uniform budget, we count blocks from the executed mask, including partial tail blocks by their token count.
\solattn's density comes from the same threshold test its kernel applies; \sparge's from its routing map at its $128{\times}64$ tile size; \svgtwo's from the actual query and key cluster sizes.
Calibration stops once the mean density lies within $\max(0.0005,\,0.02\times\text{target density})$ of the target.
\solattn's threshold could not reach all targets within this tolerance; its achieved sparsities are 80.2, 83.2, 85.3, 88.3, 90.4, 92.3, 93.9, 94.4, 95.5, 96.8, 98.0, and 99.0\% for the 12 targets.
Whole-run self-attention sparsity is $0.78\times$ the sparse-stage value (\eg, 74.1\% at 95\%), because the first 4 of 20 denoising steps and the first of 40 layers run densely.

\paragraph{\svgtwo.}
We run \svgtwo with the official recipe for \wan: 300 query and 1{,}000 key clusters, k-means with 50 initial and 2 subsequent iterations, centroids shared across the two guidance passes, a minimum of 10\% of the key clusters, and top-$p$ calibrated per target on the calibration prompts.
The minimum bounds its density from below: \svgtwo reaches 80.8, 83.4, 85.5, and 88.1\% sparsity at the first four targets and 88.7\% at every higher target, so all targets from 90\% to 99\% share one generation per prompt.

\subsection{Additional evaluation protocols}
\label{supp:evaluation-protocols}

\paragraph{HunyuanVideo.}
We use the community Diffusers release of HunyuanVideo (13B) at 960$\times$544 and 129 frames (67{,}320 video tokens, 1{,}052 key blocks), 15 denoising steps, embedded guidance 6 (one branch per step), and seed 0; the dense reference takes 1{,}342\,s on an A40.
The first 3 steps and the first block run dense.
Sparsity counts pairs of video tokens in the remaining calls; video-to-text pairs and all pairs with a text query are exact for every method and are not counted.
For \method and the uniform budget, the anchor and the per-row budget use video tokens only.
We calibrate the \solattn threshold and the \sparge top-$k$ fraction on the 3 calibration prompts.
On the 20 evaluation prompts, \solattn then runs sparser than its targets (91.8, 96.5, 97.7, and 99.2\%) and breaks 0, 0, 100, and 100\% of its videos (LPIPS 0.250, 0.364, 0.705, and 0.913).
For \cref{tab:hunyuan} we therefore run further thresholds on these 20 prompts and keep, for each target, the one whose measured sparsity is closest (90.0, 95.0, 96.8, and 99.2\%); no threshold we tried came closer to 99\% than the calibrated one.
The selection uses sparsity only, never video quality.
We then freeze these thresholds and the \sparge knobs and run 30 further prompts (\motion 1020--1049), which played no part in any selection.
On these 30 prompts alone, \method has the lowest LPIPS at every sparsity (0.190, 0.229, 0.269, and 0.337 at 90\%, 95\%, 97\%, and 99\%, against 0.226, 0.263, 0.301, and 0.407 for the uniform budget), with a lower LPIPS than the uniform budget on 22 to 27 of 30 prompts and than \solattn and \sparge on 26 to 30.
\solattn breaks 13\% and 100\% of these videos at 97\% and 99\%, \sparge 13\% and 33\%, the uniform budget 0\% and 17\%, and \method 0\% and 7\%.
Every paired comparison has the same sign and interval support as on the first 20 prompts.
For the timing, each job runs on one GPU while the other 7 GPUs of the node generate, for every method and for dense generation; the timed runs reproduce the PSNR of the quality runs exactly.
At its authors' operating point for this model, \solattn runs at 76.1\% sparsity by our count, well before the knee.
The adapter reproduces the unmodified pipeline exactly when no sparse method is attached.

\paragraph{Prompts from outside VBench.}
We take all 15 distinct text-to-video prompts shipped with the \solattn code release.
None matches a VBench prompt or a \motion prompt, under either exact or long-substring comparison.
We run them on \wan with the main protocol and the frozen baseline knobs, without recalibration.

\paragraph{Second seed.}
We rerun \motion prompts 1000--1029 with noise seed 1 at 95\% and 97\% sparsity, with new dense references and the frozen baseline knobs of the main sweep.
With these knobs, \solattn reaches 94.6\% and 97.0\% sparsity under seed 1 (94.9\% and 96.8\% under seed 0 on these prompts).
Seed 1 fixes a different initial noise for all prompts; its dense videos have 2.2$\times$ the frame-to-frame change of the seed-0 videos (higher on 30 of 30 prompts), so absolute scores are not comparable across seeds and we compare methods within a seed.
Across seeds, the per-prompt LPIPS of \method has a rank correlation of 0.50 and 0.62 at the two sparsities.
The numbers of videos that break under exactly one seed are 7 and 14 of 30 for \solattn, 9 and 6 for \sparge, 0 and 2 for the uniform budget, and 0 for \method.

\paragraph{Randomly drawn prompts.}
We draw 30 prompts with a fixed seed from all VBench dimensions, out of the 829 prompts that remain after removing duplicates, \motion, and the calibration prompts; we apply no other filter.
The baselines use the frozen knobs of the main sweep; \solattn reaches 94.2\% and 96.8\% sparsity on these prompts.
We measure the motion of a prompt as the mean absolute difference between consecutive frames of its dense video; the median is 0.010 for the random prompts and 0.016 for \motion.
When we split the 130 prompts of both sets into thirds by motion, the baselines break more often in the thirds with more motion: at 97\% sparsity, \solattn breaks 42\%, 86\%, and 91\% of the videos in the three thirds and \sparge 51\%, 84\%, and 93\%.

\subsection{Development prompts}
\label{supp:development-prompts}
\motion contains the 3 pilot prompts and the 20 frozen-confirmation prompts that we used while developing \method.
\cref{tab:heldout} repeats the paired comparison with the uniform budget on the other 77 prompts.
No conclusion changes: the largest change of any relative LPIPS difference is 2.3 points (against \sparge at 94\% sparsity), \method has a lower LPIPS than \solattn and \sparge on all 77 prompts from 95\% sparsity upward, and all broken videos of \method and the uniform budget are among the 77.
Excluding 7 further prompts that an earlier budget-allocation pilot used gives the same picture (11.3--19.5\% against the uniform budget).

\begin{table}[t]
  \centering
  \small
  \setlength{\tabcolsep}{5pt}
  \begin{tabular}{@{}l cc cc@{}}
    \toprule
    & \multicolumn{2}{c}{All 100 prompts} & \multicolumn{2}{c}{77 held-out prompts} \\
    \cmidrule(lr){2-3}\cmidrule(l){4-5}
    Sparsity & $\Delta$LPIPS & Wins & $\Delta$LPIPS & Wins \\
    \midrule
    80\% & $-14.9\%$ & 90 & $-15.1\%$ & 70 \\
    83\% & $-16.5\%$ & 93 & $-16.8\%$ & 73 \\
    85\% & $-17.2\%$ & 89 & $-17.9\%$ & 69 \\
    88\% & $-18.3\%$ & 92 & $-18.6\%$ & 73 \\
    90\% & $-19.4\%$ & 91 & $-19.9\%$ & 72 \\
    92\% & $-18.8\%$ & 90 & $-18.7\%$ & 70 \\
    94\% & $-18.9\%$ & 91 & $-17.9\%$ & 70 \\
    95\% & $-18.1\%$ & 93 & $-17.4\%$ & 71 \\
    96\% & $-17.9\%$ & 88 & $-16.7\%$ & 65 \\
    97\% & $-17.4\%$ & 89 & $-16.9\%$ & 68 \\
    98\% & $-16.0\%$ & 88 & $-15.5\%$ & 67 \\
    99\% & $-11.6\%$ & 74 & $-11.4\%$ & 57 \\
    \bottomrule
  \end{tabular}
  \caption{\textbf{\method against the uniform budget without the development prompts.} Paired relative change in LPIPS and number of prompts on which \method has the lower LPIPS. The exact sign-flip test gives $p<10^{-5}$ in every row.}
  \label{tab:heldout}
\end{table}

\subsection{\svgtwo above its sparsity limit}
\label{supp:svg2-relaxed}
\begin{table}[t]
  \centering
  \small
  \setlength{\tabcolsep}{4pt}
  \begin{tabular}{@{}lccccc@{}}
    \toprule
    Sparsity & 88\%$^\ast$ & 92\% & 95\% & 97\% & 99\% \\
    \midrule
    Minimum cluster share (\%) & 10 & 7 & 4.3 & 2.6 & 0.6 \\
    Dropped attention mass (\%) & 32 & 39 & 46 & 54 & 75 \\
    \midrule
    \svgtwo, LPIPS & .131 & .164 & .253 & .354 & .737 \\
    \svgtwo, broken & 0 & 0 & 0 & 3 & 20 \\
    \sparge, broken & -- & 0 & 3 & 15 & 20 \\
    \method, broken & -- & 0 & 0 & 0 & 0 \\
    \bottomrule
  \end{tabular}
  \caption{\textbf{\svgtwo above its official sparsity limit}, 20 \motion prompts on \wan. $^\ast$Official recipe; the other columns lower the minimum share of key clusters that \svgtwo keeps and recalibrate top-$p$, with nothing else changed.
  Broken: videos with LPIPS${}>0.5$, out of 20. Dropped attention mass: mean share of the exact attention of a query on the clusters that \svgtwo drops, on the calibration prompts.}
  \label{tab:svg2}
\end{table}
For \cref{tab:svg2} we keep the official recipe of \svgtwo and change only the minimum share of key clusters kept.
For each target, we lower the minimum just far enough for the target to be reachable (7\%, 4.3\%, 2.6\%, and 0.6\% for 92\%, 95\%, 97\%, and 99\%) and recalibrate top-$p$, using measured sparsity only.
The achieved sparsities on the 20 evaluation prompts are 92.1\%, 95.0\%, 97.0\%, and 98.9\%; these runs are the italic cells of \cref{tab:main}, which therefore cover 20 prompts.
On the same prompts, the LPIPS of \method is 0.114, 0.129, 0.147, and 0.196, and it breaks no video.
\svgtwo drops the clusters it skips, and the attention mass on the dropped clusters grows from 32\% at the official setting to 75\% at 99\% sparsity, so its failure is a case of dropped tails (\cref{sec:causes}).

\subsection{Higher resolution}
\label{supp:resolution-settings}
For \cref{tab:hd} we generate 81 frames at 720$\times$1280 with \wan (75{,}600 tokens) and otherwise keep the main protocol.
Sparse-stage self-attention takes 46\% of the dense generation time at this shape.
We recalibrate the \solattn threshold and the \sparge top-$k$ fraction on the 3 calibration prompts and evaluate \motion prompts 1000--1009, timing each generation as in the 20-second study.

\subsection{Baselines at their authors' settings}
\label{supp:author-settings}
\cref{tab:authors} runs \solattn and \sparge at the settings their code releases recommend for \wan, on \motion prompts 1000--1009 in our protocol, and runs \method and the uniform budget at the sparsity each baseline reaches.
Both baselines break no video at these settings, and \method has a lower LPIPS than each of them on 9 of 10 prompts.
The \solattn paper reports \wan at 85.1\% sparsity (720p, 81 frames, 50 denoising steps) and \svgtwo at 83.7\%; the \sparge paper reports 34--47\% sparsity on other models and no \wan numbers.
Absolute scores are not comparable with these papers, because resolution, length, and step count differ.

\begin{table}[t]
  \centering
  \small
  \setlength{\tabcolsep}{4pt}
  \begin{tabular}{@{}llccc@{}}
    \toprule
    Setting & Method & LPIPS\,$\downarrow$ & PSNR\,$\uparrow$ & SSIM\,$\uparrow$ \\
    \midrule
    \multirow{3}{*}{\shortstack[l]{\solattn, $\tau{=}1.0$\\(76.8\% sparsity)}} & \solattn & .138 & 28.66 & .818 \\
     & Uniform & .138 & 28.66 & .819 \\
     & \method & \textbf{.117} & \textbf{29.01} & \textbf{.837} \\
    \midrule
    \multirow{3}{*}{\shortstack[l]{\sparge, top-$k$ 0.5\\(49.9\% sparsity)}} & \sparge & .111 & 29.83 & .847 \\
     & Uniform & .097 & 30.19 & .852 \\
     & \method & \textbf{.086} & \textbf{30.53} & \textbf{.863} \\
    \bottomrule
  \end{tabular}
  \caption{\textbf{Baselines at the settings their authors release}, 10 \motion prompts on \wan, with \method and the uniform budget at the same sparsity. No video is broken in any row.}
  \label{tab:authors}
\end{table}

\subsection{20-second videos}
\label{supp:long-video-settings}
We generate 321 frames at 480$\times$832 with \wan (81 latent frames, 126{,}360 tokens) and otherwise keep the main protocol.
We chose this setting by profiling dense generation: sparse-stage self-attention takes 55\% of the time, against 43\% in the main setting (\cref{tab:e2e}).
We recalibrate the \solattn threshold and the \sparge top-$k$ fraction at this length on the 3 calibration prompts and evaluate \motion prompts 1000--1009.
Each timed generation runs alone on an otherwise idle GPU after a warmup at full shape; times include VAE decoding and exclude model loading.
The reported speedup is the median over prompts of the ratio of dense to sparse time.

\subsection{Metrics}
\label{supp:metrics}
LPIPS uses AlexNet features on all frames; PSNR and SSIM are frame averages; DOVER~\cite{dover} reports aesthetic (VQA-a) and technical (VQA-t) scores averaged over 3 evaluation seeds; CLIP~\cite{clip} is the mean frame-text similarity.
Dense references score VQA-a 50.1 and VQA-t 36.2 on \motion.
We do not use VBench~\cite{vbench} to rank methods, because its average does not detect collapse (\cref{tab:vbench}): \solattn at 97\% sparsity, with 69\% of its videos broken, has the highest average of all rows (0.715, against 0.685 for dense generation), because VBench flags all of its videos as dynamic.
On the dimensions that measure image quality, \method stays within 0.04 of dense generation at every sparsity, while \sparge loses 0.17 in aesthetic quality at 97\%.

\begin{table*}[t]
  \centering
  \small
  \setlength{\tabcolsep}{5pt}
  \begin{tabular}{@{}llc ccccccccc@{}}
    \toprule
    Method & Sparsity & Br. & SC & BC & TF & MS & AQ & IQ & DD & OC & Avg. \\
    \midrule
    Dense & -- & -- & .890 & .929 & .981 & .986 & .495 & .505 & .500 & .196 & .685 \\
\midrule
\method & 90\% & 0 & .880 & .924 & .981 & .986 & .484 & .524 & .530 & .200 & .689 \\
Uniform budget & 90\% & 0 & .887 & .923 & .981 & .986 & .480 & .537 & .560 & .201 & .694 \\
\solattn & 90\% & 0 & .883 & .926 & .982 & .986 & .472 & .516 & .500 & .197 & .683 \\
\sparge & 90\% & 0 & .872 & .922 & .980 & .986 & .463 & .500 & .550 & .202 & .684 \\
\midrule
\method & 95\% & 0 & .872 & .920 & .981 & .986 & .465 & .520 & .560 & .198 & .688 \\
Uniform budget & 95\% & 0 & .881 & .924 & .981 & .986 & .464 & .533 & .560 & .201 & .691 \\
\solattn & 95\% & 31 & .860 & .916 & .979 & .983 & .409 & .530 & .450 & .177 & .663 \\
\sparge & 95\% & 27 & .835 & .914 & .975 & .982 & .388 & .436 & .550 & .196 & .659 \\
\midrule
\method & 97\% & 0 & .864 & .917 & .981 & .985 & .456 & .520 & .580 & .199 & .688 \\
Uniform budget & 97\% & 0 & .873 & .917 & .981 & .986 & .453 & .536 & .550 & .202 & .687 \\
\solattn & 97\% & 69 & .846 & .911 & .973 & .977 & .361 & .526 & 1.000 & .127 & .715 \\
\sparge & 97\% & 79 & .822 & .914 & .968 & .975 & .327 & .394 & .590 & .179 & .646 \\
\bottomrule

  \end{tabular}
  \caption{\textbf{VBench dimensions on the main sweep} (\wan, 100 \motion prompts). Br.: broken videos (\%). SC: subject consistency; BC: background consistency; TF: temporal flickering; MS: motion smoothness; AQ: aesthetic quality; IQ: imaging quality; DD: dynamic degree (share of videos flagged as moving); OC: overall consistency. Avg.: unweighted mean of the 8 dimensions, not the official weighted total.}
  \label{tab:vbench}
\end{table*}

\section{Full Results}
\label{sec:full}

\subsection{Results at all target sparsities}
\label{supp:full-sweep}
\cref{tab:full} lists every method at all 12 target sparsities of the main sweep, with the achieved and whole-run sparsity, full-reference and reference-free scores, and broken videos; above 88.7\%, \svgtwo appears with the relaxed minimum of \cref{supp:svg2-relaxed}.
\cref{tab:paired} compares \method with the uniform budget on the same prompts.

\begin{table*}[t]
  \centering
  \scriptsize
  \setlength{\tabcolsep}{3.5pt}
  \begin{tabular}{@{}llrrrrrrrrrr@{}}
    \toprule
    Target & Method & $n$ & Achieved (\%) & Whole-run (\%) & LPIPS$\downarrow$ & PSNR$\uparrow$ & SSIM$\uparrow$ & CLIP$\uparrow$ & VQA-a$\uparrow$ & VQA-t$\uparrow$ & Broken (\%)$\downarrow$ \\
    \midrule
    \multirow{5}{*}{80\%} & SVG2 & 100 & 80.8 & 63.0 & \textbf{0.113} & \textbf{29.54} & \textbf{0.805} & 28.70 & 51.2 & 34.6 & 0 \\
 & SpargeAttn & 100 & 79.9 & 62.4 & 0.149 & 28.23 & 0.779 & 28.83 & 52.2 & 35.6 & 0 \\
 & Sol-Attn & 100 & 80.2 & 62.5 & 0.126 & 28.93 & 0.769 & 28.73 & 50.0 & 36.4 & 0 \\
 & Uniform budget & 100 & 80.0 & 62.4 & 0.132 & 28.75 & 0.765 & 28.72 & 50.6 & 37.0 & 0 \\
 & SPADE (ours) & 100 & 80.0 & 62.4 & \textbf{0.113} & 29.31 & 0.793 & 28.83 & 50.8 & 37.1 & 0 \\
\midrule
\multirow{5}{*}{83\%} & SVG2 & 100 & 83.4 & 65.1 & 0.125 & \textbf{29.14} & \textbf{0.798} & 28.72 & 50.9 & 34.5 & 0 \\
 & SpargeAttn & 100 & 82.9 & 64.7 & 0.163 & 27.86 & 0.771 & 28.76 & 52.9 & 35.5 & 0 \\
 & Sol-Attn & 100 & 83.2 & 64.9 & 0.132 & 28.72 & 0.764 & 28.62 & 50.2 & 36.2 & 0 \\
 & Uniform budget & 100 & 83.0 & 64.7 & 0.141 & 28.51 & 0.759 & 28.74 & 51.0 & 36.6 & 0 \\
 & SPADE (ours) & 100 & 83.0 & 64.7 & \textbf{0.117} & 29.12 & 0.788 & 28.78 & 50.5 & 37.0 & 0 \\
\midrule
\multirow{5}{*}{85\%} & SVG2 & 100 & 85.5 & 66.7 & 0.138 & 28.65 & \textbf{0.791} & 28.70 & 51.5 & 33.8 & 0 \\
 & SpargeAttn & 100 & 84.9 & 66.3 & 0.178 & 27.57 & 0.765 & 28.79 & 53.2 & 36.0 & 0 \\
 & Sol-Attn & 100 & 85.3 & 66.5 & 0.137 & 28.59 & 0.760 & 28.59 & 49.9 & 36.4 & 0 \\
 & Uniform budget & 100 & 85.0 & 66.3 & 0.147 & 28.32 & 0.754 & 28.75 & 51.3 & 37.2 & 0 \\
 & SPADE (ours) & 100 & 85.0 & 66.3 & \textbf{0.122} & \textbf{28.93} & 0.784 & 28.78 & 50.3 & 36.7 & 0 \\
\midrule
\multirow{5}{*}{88\%} & SVG2 & 100 & 88.1 & 68.7 & 0.154 & 28.11 & \textbf{0.783} & 28.69 & 51.8 & 33.3 & 0 \\
 & SpargeAttn & 100 & 88.0 & 68.7 & 0.204 & 27.03 & 0.755 & 28.75 & 54.0 & 35.3 & 0 \\
 & Sol-Attn & 100 & 88.3 & 68.9 & 0.151 & 28.26 & 0.751 & 28.63 & 49.8 & 36.0 & 0 \\
 & Uniform budget & 100 & 88.0 & 68.6 & 0.159 & 27.98 & 0.745 & 28.76 & 51.3 & 37.6 & 0 \\
 & SPADE (ours) & 100 & 88.0 & 68.6 & \textbf{0.129} & \textbf{28.65} & 0.779 & 28.71 & 51.0 & 37.1 & 0 \\
\midrule
\multirow{5}{*}{90\%} & SVG2 $\ddagger$ & 100 & 88.7 & 69.2 & 0.160 & 28.00 & \textbf{0.780} & 28.63 & 52.0 & 33.3 & 0 \\
 & SpargeAttn & 100 & 90.0 & 70.2 & 0.230 & 26.48 & 0.746 & 28.75 & 54.2 & 34.6 & 0 \\
 & Sol-Attn & 100 & 90.4 & 70.5 & 0.167 & 27.92 & 0.743 & 28.53 & 49.6 & 36.3 & 0 \\
 & Uniform budget & 100 & 90.0 & 70.2 & 0.168 & 27.72 & 0.738 & 28.72 & 51.4 & 37.5 & 0 \\
 & SPADE (ours) & 100 & 90.0 & 70.2 & \textbf{0.135} & \textbf{28.45} & 0.775 & 28.72 & 51.3 & 36.8 & 0 \\
\midrule
\multirow{6}{*}{92\%} & \textit{SVG2}$^\ast$ & \textit{20} & \textit{92.1} & -- & \textit{0.164} & \textit{29.46} & \textit{0.857} & -- & -- & \textit{26.0} & \textit{0} \\
 & \textit{SPADE (ours)}$^\ast$ & \textit{20} & \textit{92.0} & \textit{71.8} & \textit{\textbf{0.114}} & \textit{\textbf{30.65}} & \textit{\textbf{0.864}} & \textit{27.05} & \textit{47.1} & \textit{29.7} & \textit{0} \\
 & SpargeAttn & 100 & 92.0 & 71.8 & 0.276 & 25.62 & 0.729 & 28.69 & 53.9 & 34.0 & 1 \\
 & Sol-Attn & 100 & 92.3 & 72.0 & 0.187 & 27.50 & 0.734 & 28.50 & 48.9 & 35.6 & \textbf{0} \\
 & Uniform budget & 100 & 92.0 & 71.8 & 0.175 & 27.49 & 0.732 & 28.80 & 51.6 & 37.5 & \textbf{0} \\
 & SPADE (ours) & 100 & 92.0 & 71.8 & \textbf{0.142} & \textbf{28.22} & \textbf{0.770} & 28.66 & 51.3 & 36.5 & \textbf{0} \\
\midrule
\multirow{4}{*}{94\%} & SpargeAttn & 100 & 94.0 & 73.3 & 0.355 & 24.37 & 0.702 & 28.24 & 50.0 & 29.1 & 13 \\
 & Sol-Attn & 100 & 93.9 & 73.2 & 0.239 & 26.68 & 0.716 & 28.23 & 47.2 & 34.2 & 2 \\
 & Uniform budget & 100 & 94.0 & 73.3 & 0.188 & 27.19 & 0.726 & 28.78 & 51.2 & 37.1 & \textbf{0} \\
 & SPADE (ours) & 100 & 94.0 & 73.3 & \textbf{0.152} & \textbf{27.94} & \textbf{0.765} & 28.57 & 51.0 & 36.4 & \textbf{0} \\
\midrule
\multirow{6}{*}{95\%} & \textit{SVG2}$^\ast$ & \textit{20} & \textit{95.0} & -- & \textit{0.253} & \textit{27.51} & \textit{0.832} & -- & -- & \textit{24.1} & \textit{0} \\
 & \textit{SPADE (ours)}$^\ast$ & \textit{20} & \textit{95.0} & \textit{74.1} & \textit{\textbf{0.129}} & \textit{\textbf{29.92}} & \textit{\textbf{0.859}} & \textit{26.67} & \textit{47.3} & \textit{29.1} & \textit{0} \\
 & SpargeAttn & 100 & 95.0 & 74.1 & 0.413 & 23.45 & 0.681 & 27.83 & 46.7 & 25.2 & 27 \\
 & Sol-Attn & 100 & 94.4 & 73.7 & 0.413 & 24.32 & 0.675 & 27.02 & 45.1 & 29.3 & 31 \\
 & Uniform budget & 100 & 95.0 & 74.1 & 0.196 & 26.97 & 0.722 & 28.69 & 51.3 & 36.9 & \textbf{0} \\
 & SPADE (ours) & 100 & 95.0 & 74.1 & \textbf{0.160} & \textbf{27.74} & \textbf{0.762} & 28.49 & 51.0 & 35.9 & \textbf{0} \\
\midrule
\multirow{4}{*}{96\%} & SpargeAttn & 100 & 96.0 & 74.9 & 0.491 & 22.42 & 0.656 & 27.02 & 42.6 & 20.1 & 50 \\
 & Sol-Attn & 100 & 95.5 & 74.5 & 0.589 & 21.71 & 0.607 & 25.04 & 38.8 & 18.0 & 61 \\
 & Uniform budget & 100 & 96.0 & 74.9 & 0.208 & 26.75 & 0.717 & 28.69 & 50.9 & 36.4 & \textbf{0} \\
 & SPADE (ours) & 100 & 96.0 & 74.9 & \textbf{0.170} & \textbf{27.43} & \textbf{0.757} & 28.45 & 51.1 & 35.6 & \textbf{0} \\
\midrule
\multirow{6}{*}{97\%} & \textit{SVG2}$^\ast$ & \textit{20} & \textit{97.0} & -- & \textit{0.354} & \textit{25.50} & \textit{0.800} & -- & -- & \textit{19.8} & \textit{15} \\
 & \textit{SPADE (ours)}$^\ast$ & \textit{20} & \textit{97.0} & \textit{75.7} & \textit{\textbf{0.147}} & \textit{\textbf{29.21}} & \textit{\textbf{0.852}} & \textit{26.73} & \textit{48.9} & \textit{28.6} & \textit{\textbf{0}} \\
 & SpargeAttn & 100 & 97.0 & 75.7 & 0.573 & 21.39 & 0.629 & 26.25 & 39.3 & 14.7 & 79 \\
 & Sol-Attn & 100 & 96.8 & 75.5 & 0.579 & 20.96 & 0.588 & 23.90 & 30.8 & 13.6 & 69 \\
 & Uniform budget & 100 & 97.0 & 75.7 & 0.223 & 26.43 & 0.709 & 28.58 & 50.8 & 35.2 & \textbf{0} \\
 & SPADE (ours) & 100 & 97.0 & 75.7 & \textbf{0.184} & \textbf{27.06} & \textbf{0.750} & 28.34 & 51.6 & 35.0 & \textbf{0} \\
\midrule
\multirow{4}{*}{98\%} & SpargeAttn & 100 & 98.0 & 76.5 & 0.675 & 20.26 & 0.587 & 24.59 & 35.2 & 8.9 & 93 \\
 & Sol-Attn & 100 & 98.0 & 76.4 & 0.512 & 21.11 & 0.611 & 23.55 & 25.9 & 11.1 & 54 \\
 & Uniform budget & 100 & 98.0 & 76.4 & 0.244 & 25.96 & 0.700 & 28.39 & 49.5 & 32.8 & \textbf{1} \\
 & SPADE (ours) & 100 & 98.0 & 76.4 & \textbf{0.205} & \textbf{26.49} & \textbf{0.738} & 28.16 & 51.4 & 34.1 & \textbf{1} \\
\midrule
\multirow{6}{*}{99\%} & \textit{SVG2}$^\ast$ & \textit{20} & \textit{98.9} & -- & \textit{0.737} & \textit{21.02} & \textit{0.645} & -- & -- & \textit{3.1} & \textit{100} \\
 & \textit{SPADE (ours)}$^\ast$ & \textit{20} & \textit{99.0} & \textit{77.2} & \textit{\textbf{0.196}} & \textit{\textbf{27.25}} & \textit{\textbf{0.830}} & \textit{26.39} & \textit{48.0} & \textit{25.9} & \textit{\textbf{0}} \\
 & SpargeAttn & 100 & 99.0 & 77.2 & 0.749 & 18.22 & 0.553 & 22.46 & 12.6 & 1.9 & 99 \\
 & Sol-Attn & 100 & 99.0 & 77.2 & 0.465 & 21.79 & 0.635 & 23.37 & 23.5 & 8.8 & 42 \\
 & Uniform budget & 100 & 99.0 & 77.2 & 0.281 & 25.16 & 0.685 & 27.90 & 47.1 & 28.7 & 5 \\
 & SPADE (ours) & 100 & 99.0 & 77.2 & \textbf{0.248} & \textbf{25.33} & \textbf{0.719} & 27.49 & 49.7 & 31.1 & \textbf{2} \\
\bottomrule

  \end{tabular}
  \caption{\textbf{All methods at all 12 sparsities.} Around and past the knee (92--99\%), the regime this paper targets, \method has the best LPIPS, PSNR, and SSIM in every block. Means over scored prompts; compare rows with different $n$ through \cref{tab:paired} or \cref{tab:main}. \cref{tab:kernel,tab:e2e} give timings. $\ddagger$\,\svgtwo at its official maximum, 88.7\%. $^\ast$\,Italic: \svgtwo with a lowered minimum share of key clusters (\cref{supp:svg2-relaxed}) and \method, on the 20 prompts of the italic cells of \cref{tab:main}; --: not scored. Bold: best LPIPS, PSNR, SSIM, and broken share per sparsity, ranking the 100- and 20-prompt rows separately.}
  \label{tab:full}
\end{table*}

\begin{table}[t]
  \centering
  \scriptsize
  \setlength{\tabcolsep}{2.5pt}
  \begin{tabular}{@{}lrrrrcrr@{}}
    \toprule
    Sp. & $n$ & Uniform & \method & $\Delta$ & 95\% CI & Rel. & Wins \\
    \midrule
    80\% & 100 & 0.1325 & 0.1127 & -0.0198 & [-0.0234, -0.0164] & -14.9\% & 90/100 \\
83\% & 100 & 0.1406 & 0.1173 & -0.0233 & [-0.0273, -0.0194] & -16.5\% & 93/100 \\
85\% & 100 & 0.1469 & 0.1216 & -0.0253 & [-0.0301, -0.0207] & -17.2\% & 89/100 \\
88\% & 100 & 0.1585 & 0.1295 & -0.0290 & [-0.0343, -0.0240] & -18.3\% & 92/100 \\
90\% & 100 & 0.1679 & 0.1352 & -0.0327 & [-0.0388, -0.0267] & -19.4\% & 91/100 \\
92\% & 100 & 0.1750 & 0.1422 & -0.0328 & [-0.0389, -0.0271] & -18.8\% & 90/100 \\
94\% & 100 & 0.1880 & 0.1524 & -0.0356 & [-0.0422, -0.0292] & -18.9\% & 91/100 \\
95\% & 100 & 0.1959 & 0.1605 & -0.0354 & [-0.0422, -0.0289] & -18.1\% & 93/100 \\
96\% & 100 & 0.2077 & 0.1705 & -0.0372 & [-0.0450, -0.0299] & -17.9\% & 88/100 \\
97\% & 100 & 0.2231 & 0.1844 & -0.0388 & [-0.0469, -0.0310] & -17.4\% & 89/100 \\
98\% & 100 & 0.2441 & 0.2050 & -0.0391 & [-0.0480, -0.0308] & -16.0\% & 88/100 \\
99\% & 100 & 0.2808 & 0.2481 & -0.0327 & [-0.0438, -0.0215] & -11.6\% & 74/100 \\
\bottomrule

  \end{tabular}
  \caption{\textbf{Paired LPIPS, \method vs.\ uniform budget}, same prompts, all sparsities. CI: bootstrap over prompts. Exact sign-flip $p<10^{-5}$ at every sparsity.}
  \label{tab:paired}
\end{table}

\section{Knee Analysis Details}
\label{sec:knee-details}

\paragraph{Notes on \cref{tab:causes}.}
All rows run in the \solattn kernel.
With \sparge's block map and dropped tails, this kernel gives LPIPS 0.551 and 0.741 at 97\% and 99\% sparsity, against 0.535 and 0.733 for the stock \sparge kernel, and both break 15 and 20 of the 20 videos; the 8-bit quantization of \sparge is therefore not the cause of its failure.
The floor is a per-row minimum of $0.75\times$ the uniform count, and the rest of the same total budget is spent by score.

\subsection{Starved rows}
\label{supp:starved-rows}
\begin{table}[t]
  \centering
  \small
  \setlength{\tabcolsep}{4pt}
  \begin{tabular}{@{}lcccc@{}}
    \toprule
    Sparsity & 90\% & 95\% & 97\% & 99\% \\
    \midrule
    Starved rows (\%) & 0 & 3 & 25 & 79 \\
    Their share of the error (\%) & 0 & 8 & 41 & 88 \\
    Their relative error & -- & .66 & .64 & .64 \\
    Error of rows with $\ge64$ blocks & .25 & .27 & .28 & .31 \\
    \midrule
    Call error, threshold router & .247 & .357 & .499 & .616 \\
    Call error, uniform router & .238 & .301 & .351 & .470 \\
    \bottomrule
  \end{tabular}
  \caption{\textbf{Starved rows under \solattn's threshold router} (pooled tail).
  Starved rows are query rows that keep at most 3 exact key blocks, \ie, only the forced diagonal band, measured on the dense trajectory of 4 \motion prompts (3 denoising steps, 4 layers, conditional branch).
  Errors are relative $\ell_2$ errors of the attention output.
  The last two rows compare the error of the whole call under the threshold router and under the uniform router.}
  \label{tab:starved}
\end{table}

The threshold $\mu_i+\tau\sigma_i$ of \solattn is relative to the score distribution of each row, so at large $\tau$ some rows keep only the forced diagonal band.
\cref{tab:starved} measures these rows: at 97\% sparsity, 25\% of the rows keep at most 3 exact blocks and carry 41\% of the attention error; at 99\%, they are 79\% of the rows and carry 88\% of the error.
The uniform router has a lower call error at every sparsity (0.351 against 0.499 at 97\%).
In a one-step screen on calibration prompts, removing the per-row floor raises the error of the guided noise prediction by 86--111\% at 95--98.5\% sparsity (\cref{tab:floor}).

\subsection{Allocation policies}
\label{supp:allocation}
Error sensitivity varies across layers, heads, and timesteps: on held-out prompts of Wan2.1-T2V-1.3B, the 10\% most error-prone (layer, head) cells carry 54\% of the attention error of a uniform allocation.
We tested four allocation policies at an identical total of exact blocks per attention call; only the per-row counts change.
All experiments in this subsection use 10 pilot prompts from \motion or 4 calibration prompts, as stated, and the \solattn kernel.
\begin{itemize}[leftmargin=*,topsep=1pt,itemsep=0pt]
  \item \emph{Calibrated}: counts per (step, layer, head), solved greedily on the convex hull of attention-error curves from 5 calibration prompts.
  \item \emph{Online}: each row keeps 80\% of the uniform count, and the remaining blocks go to the rows with the highest estimated error, shared across guidance branches.
  \item \emph{Floor}: the threshold router with a per-row floor (\cref{sec:causes}), with constant or row-adaptive floors.
  \item \emph{Head}: counts per head from calibration, frozen before a 20-prompt confirmation.
\end{itemize}
Calibrated budgets beat the uniform budget only at 85\% sparsity (LPIPS 0.134 vs.\ 0.155, 10/10 prompts); above 90\%, they lower LPIPS by at most 4\% and are 8--9\% worse at 94--96.5\% (0.209 vs.\ 0.194; 0.226 vs.\ 0.208).
Online reallocation stays within 0.008 LPIPS of uniform at every level from 80\% to 98.5\%.
Adaptive floors tie a constant floor up to 95\% and are worse above it, and the best constant floor rises with sparsity until it nearly equals the uniform count.
Head allocation gives the largest gain, a 3.6\% lower LPIPS at 98.5\% (13/20 wins), but lowers DOVER aesthetic quality by 2.0 points.
The uniform budget is a strong default that needs no calibration.

\paragraph{Floors.}
\cref{tab:floor} reports a one-step screen: starting from the dense latent at steps 6, 11, and 16 of 4 calibration prompts, we run one sparse forward pass and measure the error of the guided noise prediction.
The screen agrees with videos on all three comparisons we checked (\eg, at 98.5\%, a 0.75 floor beats a 0.5 floor in 11/12 screen pairs and 9/10 videos).
A row-adaptive floor (set from attention spread, mass coverage, or estimated tail error, at the same mean) never beat the constant floor.

\begin{table}[t]
  \centering
  \small
  \setlength{\tabcolsep}{4pt}
  \begin{tabular}{@{}lccccc@{}}
    \toprule
    Sparsity & $\varrho{=}0$ & .25 & .5 & .75 & .9 \\
    \midrule
    90\% & +12.7 & +0.5 & 0 & +0.9 & +0.9 \\
    95\% & +94.6 & +4.4 & 0 & $-$0.5 & $-$0.9 \\
    97.5\% & +111.2 & +19.6 & 0 & $-$2.2 & $-$3.1 \\
    98.5\% & +86.3 & +86.3 & 0 & $-$9.6 & $-$11.3 \\
    \bottomrule
  \end{tabular}
  \caption{\textbf{Removing the per-row floor of the threshold router causes the collapse.} Change (\%) in guided-noise error relative to a floor of $\varrho{=}0.5$ times the uniform count; same block budget per call.}
  \label{tab:floor}
\end{table}

\paragraph{Budget allocation.}
\cref{tab:alloc} compares calibrated and uniform budgets on videos.
The calibrated table assigns integer budgets to 16 sparse steps $\times$ 39 layers $\times$ 40 heads, with the same total per call.
On a guided-noise screen at 94/96.5/98.5\%, online rules changed the error relative to uniform by: row-level reallocation with a 0.8 floor, shared across guidance branches, $-0.1/-1.4/-1.3\%$; head-level per branch, $+3.1/+3.4/+2.0\%$; head-level shared, $+1.6/+1.8/+0.7\%$; calibrated table, $+0.4/+0.3/-2.3\%$.
Head-level allocation lowers the error of the conditional branch alone by about 3\% but raises it after guidance, because separate allocations decorrelate the errors of the two branches and the guidance scale of 5 amplifies their difference.

\begin{table}[t]
  \centering
  \small
  \setlength{\tabcolsep}{3.5pt}
  \begin{tabular}{@{}lcccccc@{}}
    \toprule
    Budget & 85\% & 90\% & 94\% & 96.5\% & 97.5\% & 98.5\% \\
    \midrule
    Uniform & .155 & .175 & .194 & .208 & .230 & .254 \\
    Calibrated & .134 & .178 & .209 & .226 & .221 & .248 \\
    Cal.\ wins & 10/10 & 4/10 & 2/10 & 2/10 & 7/10 & 4/10 \\
    \bottomrule
  \end{tabular}
  \caption{\textbf{Calibrated budgets help only at moderate sparsity.} Mean LPIPS, 10 pilot prompts, same router, kernel, pooled tail, and block total.}
  \label{tab:alloc}
\end{table}

\subsection{Calibration and probe diagnostics}
\label{supp:check-calibration}

\paragraph{Calibrating the call-level check.}
\cref{tab:vcal} shows how the tolerance $\tau$ and the failure rate $\alpha$ of \cref{alg:verify} trade off for \method at 97\% sparsity, on the 3 calibration prompts (3{,}744 sparse calls; $p{=}64$, $\delta{=}0.01$, $E{=}3$).
At the base budget, the relative row error has a median of 0.155, a 90th percentile of 0.309, and a 99th percentile of 0.452; each doubling of the budget lowers the mean row error, from 0.169 to 0.127, 0.092, and 0.061.
We chose $\tau{=}0.4$ and $\alpha{=}0.2$, the tightest setting on this grid that escalates fewer than 15\% of the calibration calls without any dense fallback.
A tighter tolerance is possible at a higher cost: $\tau{=}0.2$ escalates 60\% of the calls and sends 7\% of them to dense attention.

\begin{table}[t]
  \centering
  \small
  \setlength{\tabcolsep}{5pt}
  \begin{tabular}{@{}lccc@{}}
    \toprule
    $\tau$ & $\alpha{=}0.1$ & $\alpha{=}0.2$ & $\alpha{=}0.3$ \\
    \midrule
    0.2 & 69.2 / 24.9 & 59.7 / 6.6 & 52.7 / 1.7 \\
    0.3 & 50.7 / 1.3 & 37.0 / 0.0 & 25.8 / 0.0 \\
    0.4 & 28.4 / 0.0 & \textbf{10.7 / 0.0} & 3.4 / 0.0 \\
    0.5 & 4.7 / 0.0 & 0.1 / 0.0 & 0.0 / 0.0 \\
    \bottomrule
  \end{tabular}
  \caption{\textbf{Calibration of the call-level check} for \method at 97\% sparsity: escalated calls (\%) / calls that fall back to dense attention (\%), on the 3 calibration prompts. Bold: the setting used in \cref{tab:verify}.}
  \label{tab:vcal}
\end{table}

\subsection{Audit of the call-level check}
\label{supp:check-audit}
\cref{tab:audit} audits \cref{alg:verify} against exact attention.
For every attempt of every sparse call, we compute exact attention on 4{,}096 uniformly random rows, independent of the 64 probe rows, and estimate the true fraction $f$ of rows with a relative error above $\tau$.
The test bounds the probability that an attempt with $f>\alpha$ is accepted by $\delta{=}1\%$; the measured probability (last column) is at most 0.18\% in every setting.
\method has by far the fewest attempts with $f>\alpha$ at every sparsity, so a single accepted one moves its rate the most: at 99\%, its 0.17\% is 2 of 1{,}146 attempts, against 2 of 8{,}334 for \solattn and 1 of 6{,}991 for \sparge.
Of the accepted calls, at most 0.08\% have $f>\alpha$ (0 to 3 calls per setting), for all three methods and for \method on 10 held-out prompts.
The audit treats the calls of a generation as independent.

\begin{table}[t]
  \centering
  \small
  \setlength{\tabcolsep}{2.5pt}
  \begin{tabular}{@{}llcccc@{}}
    \toprule
     & & Accepted & of which & Attempts & of which \\
    Method & Sp. & calls & $f>\alpha$ & with $f>\alpha$ & accepted (\%) \\
    \midrule
    \method & 95\% & 3{,}744 & 0 & 0 & -- \\
    \solattn & 95\% & 3{,}736 & 2 & 2{,}720 & 0.07 \\
    \sparge & 95\% & 3{,}744 & 3 & 1{,}706 & 0.18 \\
    \method & 97\% & 3{,}744 & 0 & 95 & 0.00 \\
    \solattn & 97\% & 3{,}552 & 0 & 4{,}589 & 0.00 \\
    \sparge & 97\% & 3{,}687 & 1 & 3{,}222 & 0.03 \\
    \method & 99\% & 3{,}739 & 2 & 1{,}146 & 0.17 \\
    \solattn & 99\% & 2{,}902 & 2 & 8{,}334 & 0.02 \\
    \sparge & 99\% & 3{,}066 & 1 & 6{,}991 & 0.01 \\
    \midrule
    \method$^\ast$ & 95\% & 12{,}480 & 0 & 94 & 0.00 \\
    \method$^\ast$ & 97\% & 12{,}480 & 1 & 826 & 0.12 \\
    \bottomrule
  \end{tabular}
  \caption{\textbf{Audit of the call-level check} ($\tau{=}0.4$, $\alpha{=}0.2$, $p{=}64$, $\delta{=}0.01$, $E{=}3$). $f$: true fraction of rows with error above $\tau$, estimated from 4{,}096 audit rows. Calls that are not accepted fall back to dense attention.
  Upper block: 3 calibration prompts (3{,}744 sparse calls per row). $^\ast$: 10 held-out \motion prompts that are neither calibration nor development prompts (12{,}480 calls per row); on these prompts the check adds 1.7\% and 4.5\% to the generation time.}
  \label{tab:audit}
\end{table}

\subsection{Definition of a broken video}
\label{supp:broken-definition}
\cref{tab:brokendef} recomputes the share of broken videos on the main sweep under other LPIPS cutoffs and under two criteria that do not use LPIPS.
For every LPIPS cutoff from 0.3 to 0.7 in steps of 0.05 and every sparsity, \method breaks no more videos than any other method, and with a cutoff of 0.55 or more it breaks none at any sparsity.
\solattn exceeds 10\% broken videos at 95\% sparsity for every cutoff up to 0.65.
Under the PSNR and DOVER criteria, \method flags 0--3\% of the videos up to 97\% sparsity, while the baselines collapse under both.

\begin{table}[t]
  \centering
  \small
  \setlength{\tabcolsep}{4pt}
  \begin{tabular}{@{}llcccc@{}}
    \toprule
    Criterion & Method & 90\% & 95\% & 97\% & 99\% \\
    \midrule
    \multirow{4}{*}{LPIPS${}>0.3$} & \method & 0 & 4 & 8 & 30 \\
     & Uniform & 2 & 11 & 24 & 42 \\
     & \solattn & 2 & 66 & 96 & 86 \\
     & \sparge & 22 & 82 & 96 & 100 \\
    \midrule
    \multirow{4}{*}{LPIPS${}>0.4$} & \method & 0 & 0 & 1 & 10 \\
     & Uniform & 0 & 1 & 1 & 19 \\
     & \solattn & 0 & 49 & 84 & 66 \\
     & \sparge & 2 & 58 & 89 & 99 \\
    \midrule
    \multirow{4}{*}{\shortstack[l]{LPIPS${}>0.5$\\(paper)}} & \method & 0 & 0 & 0 & 2 \\
     & Uniform & 0 & 0 & 0 & 5 \\
     & \solattn & 0 & 31 & 69 & 42 \\
     & \sparge & 0 & 27 & 79 & 99 \\
    \midrule
    \multirow{4}{*}{LPIPS${}>0.6$} & \method & 0 & 0 & 0 & 0 \\
     & Uniform & 0 & 0 & 0 & 0 \\
     & \solattn & 0 & 18 & 49 & 17 \\
     & \sparge & 0 & 6 & 42 & 93 \\
    \midrule
    \multirow{4}{*}{PSNR${}<20$\,dB} & \method & 2 & 3 & 3 & 8 \\
     & Uniform & 2 & 2 & 3 & 6 \\
     & \solattn & 1 & 17 & 46 & 36 \\
     & \sparge & 4 & 19 & 37 & 79 \\
    \midrule
    \multirow{4}{*}{\shortstack[l]{DOVER-t below\\half of dense}} & \method & 0 & 2 & 1 & 9 \\
     & Uniform & 1 & 1 & 2 & 11 \\
     & \solattn & 2 & 19 & 68 & 89 \\
     & \sparge & 0 & 23 & 60 & 99 \\
    \bottomrule
  \end{tabular}
  \caption{\textbf{Share of broken videos (\%) under other definitions}, main sweep (\wan, 100 \motion prompts). LPIPS and PSNR are against the dense video; DOVER-t is the DOVER technical score.}
  \label{tab:brokendef}
\end{table}

\subsection{Other fidelity metrics}
\label{supp:fidelity-metrics}
\cref{tab:metrics} scores the stored videos of the main sweep (2{,}400 sparse videos at six sparsities) with DISTS~\cite{dists}, LPIPS with VGG features, FVD~\cite{fvd} (I3D features, all non-overlapping 16-frame clips, a method's videos against the dense videos of the same prompts), and a flow-warping error~\cite{warperror} computed with RAFT~\cite{raft}.
A frozen video has a low warping error, so we report the absolute difference from the warping error of the dense video.
Across videos, LPIPS-VGG, DISTS, and the warping difference have rank correlations of 0.95, 0.76, and 0.74 with the LPIPS of the main text.
Against \solattn and \sparge, every paired difference favors \method and every 95\% bootstrap interval excludes zero, at all six sparsities and for all four metrics.
Against the uniform budget, LPIPS-VGG favors \method on 95--97 of 100 prompts up to 97\% sparsity and on 78 at 99\%, DISTS on 74--86 prompts up to 97\%, and FVD is lower at every sparsity (136 against 165 at 95\%), with intervals that exclude zero up to 97\%.
On HunyuanVideo (20 prompts), all four metrics favor \method over \solattn and \sparge, and LPIPS-VGG, FVD, and the warping difference favor it over the uniform budget at every sparsity.
On the 20-second videos (10 prompts), DISTS and LPIPS-VGG favor \method over all methods.

\paragraph{Detail.}
A lower LPIPS could hide lost detail, so we measure the sharpness of every stored video: the Sobel gradient magnitude and the Laplacian variance of the luma, as ratios to the dense video (1 = as sharp as dense), with both measures fixed before scoring.
On \wan, \method keeps the detail of dense generation from 90\% to 99\% sparsity (Sobel 1.01--1.04, Laplacian variance 1.02--1.05), while the uniform budget adds high-frequency content that dense generation lacks (1.05--1.08 and 1.05--1.19), and \solattn and \sparge reach Sobel ratios of 1.49 and 1.15 at 97\%.
\method is closer to dense than the uniform budget on 65--81 of 100 prompts under both measures and at every sparsity (paired 95\% intervals exclude zero).

\subsection{The check where \method breaks}
\label{supp:check-failures}
\cref{tab:verify-breaks} uses the two prompts that \method breaks at 99\% sparsity (1033 and 1088), the 10 prompts with the next-highest LPIPS at 99\%, and prompt 1033 at 98\%, the only video that breaks there (LPIPS 0.523 without the check and 0.416 with it, at 9\% more time).
Each verified run is paired with an unverified run of the same code in the same queue.
The one prompt that stays broken without warmup (1000) ends just above the cutoff (LPIPS 0.52 and 0.51), with every call certified: the check bounds the error of each call, not the accumulated error of a generation.

\subsection{Kernel memory}
\label{supp:kernel-memory}
For one attention call of \wan (1.96\,GB of inputs, not counted), the peak allocation is 0.67\,GB for dense attention, 0.71--0.73\,GB for the \method kernel, 2.05\,GB for \sparge, 2.64\,GB for the uniform budget, and 2.66\,GB for \solattn, at every sparsity from 90\% to 99\%.
The model weights dominate the memory of a full generation: its peak is 36.5--37.2\,GB allocated and 38.5\,GB on the device for every method.

\subsection{Step-caching setup}
\label{supp:implementation-controls}
\cref{tab:teacache} uses the TeaCache runtime for \wan that ships with the \solattn release, unmodified, at its defaults (threshold 0.12, active from step 2 to step 18).
With the threshold set to zero it reproduces dense generation exactly.
All arms are timed with one job per GPU and all 8 GPUs busy.
In a control, the same dense generation differs by $-4.6\%$ to $+2.1\%$ in time between GPUs of the node, which bounds the precision of every end-to-end timing in the paper.

\subsection{Sampling-based row certificates}
\label{supp:row-certificates}
We evaluated vAttention-style~\cite{vattention} $(\epsilon,\delta)$ budgets on top of the floor router, on 10 pilot prompts at steps 6, 11, and 16, both guidance branches, all layers and heads, with 128 probe queries per call compared against dense attention.
Across certificates on the denominator, numerator, and output, $\epsilon\in\{0.05,0.1,0.2,0.3\}$, and $\delta\in\{0.05,0.2\}$, the denominator and numerator certificates missed their nominal coverage in 32 of 48 settings, because the 2.5\% base sample underestimates the variance of the tail; with the true variance, all 48 settings met coverage.
The output certificate met coverage but required 27--96\% attention density at $\delta{=}0.05$, and Hoeffding budgets were vacuous (79--100\% density).
At matched density, pooled summaries had lower error than residual sampling.
These results motivate certifying calls rather than rows (\cref{sec:verify}).

\section{Extended Experiments}
\label{sec:extended}

This section gives the full version of every experiment that the main paper summarizes, with its tables.

\subsection{Main results: details}
\label{supp:main}

\cref{tab:main,fig:broken,fig:paired} summarize the sweep.
\emph{From 83\% sparsity upward, \method has the lowest LPIPS of all methods at every sparsity.}
Against the uniform budget, which shares its router and budget, \method lowers LPIPS by 12--19\% at all 12 levels and wins on 74--93 of 100 prompts at each level (exact sign-flip test, $p<10^{-5}$ at every level).
SSIM improves on at least 96 of 100 prompts at every level, and PSNR improves by 0.5--0.8\,dB from 80\% to 98\%.
At 99\%, the PSNR gain shrinks to 0.17\,dB (95\% interval $[-0.05,0.41]$).
Against \solattn, the gap is 10\% at 80\% sparsity and grows to 47--71\% past its knee; against \sparge, it ranges from 25\% to 70\%.
From 95\% sparsity upward, \method has a lower LPIPS than both on every one of the 100 prompts.
At 98\% and 99\% sparsity, \method breaks 1 and 2 of 100 videos and the uniform budget 1 and 5.
These results do not depend on the 23 development prompts: on the other 77, \method lowers LPIPS by 11--20\% against the uniform budget (57--73 wins at each level, $p<10^{-5}$) and by 11--71\% against \solattn and \sparge, and the broken videos of \method and the uniform budget are the same.
A confirmation run fixed in advance shows the same gain (\cref{supp:confirm}).

Before the knee, \solattn's adaptive threshold beats the uniform budget (0.137 vs.\ 0.147 at 85\%), which agrees with its design goal.
\method beats both: the anchored summary gains more than the threshold does, and it keeps the uniform budget's robustness past the knee.
\method also has the lower LPIPS at the settings that the authors of \solattn and \sparge release (\cref{tab:authors}).

\paragraph{\svgtwo.}
With its official recipe, \svgtwo is the strongest baseline at moderate sparsity.
At 80\%, it ties \method in LPIPS (0.113 for both, at 80.8\% achieved sparsity) and has a 0.23\,dB higher PSNR.
From 83\% upward \method is better, by 6--16\% LPIPS up to 88.7\% and by 30--73\% from 92\% to 99\%, where \svgtwo runs with the relaxed minimum of \cref{supp:svg2-relaxed}.
With this recipe, \svgtwo cannot run above 88.7\% sparsity (\cref{tab:svg2} relaxes it), and its clustering makes generation slower than dense at 80\% sparsity (2{,}553\,s against 2{,}281\,s in the sweep, on shared GPUs) and only $1.09\times$ faster at its maximum.
\cref{supp:more-baselines} adds a further baseline, XAttention~\cite{xattention}.

\begin{table}[t]
  \centering
  \small
  \setlength{\tabcolsep}{2.2pt}
  \begin{tabular}{@{}l cccc cccc@{}}
    \toprule
    & \multicolumn{4}{c}{95\%} & \multicolumn{4}{c}{97\%} \\
    \cmidrule(lr){2-5}\cmidrule(l){6-9}
    Method & DISTS & LP$_\text{V}$ & FVD & Warp & DISTS & LP$_\text{V}$ & FVD & Warp \\
    \midrule
    \sparge & .308 & .444 & 617 & 5.7 & .380 & .549 & 1105 & 13.0 \\
    \solattn & .283 & .428 & 551 & 4.2 & .388 & .529 & 1126 & 11.1 \\
    Uniform & .170 & .295 & 165 & 1.2 & .187 & .312 & 211 & 1.4 \\
    \textbf{\method} & \textbf{.155} & \textbf{.263} & \textbf{136} & \textbf{0.9} & \textbf{.174} & \textbf{.281} & \textbf{158} & 1.4 \\
    \bottomrule
  \end{tabular}
  \caption{\textbf{Other fidelity metrics} on the main sweep (\wan, 100 \motion prompts); lower is closer to dense generation for all.
  DISTS~\cite{dists} and LPIPS with VGG features (LP$_\text{V}$): per frame against the dense video. FVD~\cite{fvd}: between the videos of a method and the dense videos.
  Warp: absolute difference between the flow-warping error~\cite{warperror} of a video and that of its dense counterpart ($\times10^{3}$), a measure of temporal consistency.}
  \label{tab:metrics}
\end{table}

\paragraph{Other fidelity metrics.}
\cref{tab:metrics} repeats the comparison with three other full-reference metrics and one temporal metric on the same videos; \cref{supp:fidelity-metrics} gives the paired tests.

\paragraph{Reference-free quality.}
The DOVER technical score~\cite{dover} of \method is 20--29 points higher than those of \solattn and \sparge at 97--99\% sparsity, 2.5--3.8 points higher than \svgtwo before the knee, and 1.3--2.4 points higher than the uniform budget at 98--99\%.
We use LPIPS as the primary metric because reference-free scores do not penalize a sparse video that diverges from its dense counterpart (\cref{supp:metrics}).

\subsection{Frozen confirmation}
\label{supp:confirm}

We developed \method on 3 pilot prompts at 98.5\% sparsity.
Before running any confirmation video, we froze its settings and fixed 20 other \motion prompts (sampled with a fixed seed), 3 sparsities, the primary metric, and the tests.
On these prompts, \method lowers LPIPS relative to the uniform budget by 21.1\%, 21.8\%, and 19.9\% at 95\%, 97.5\%, and 98.5\% sparsity, with 19, 19, and 18 wins out of 20.
The paired differences are $-0.037$ $[-0.049,-0.026]$, $-0.047$ $[-0.067,-0.029]$, and $-0.048$ $[-0.068,-0.030]$ (95\% bootstrap intervals), and exact sign-flip tests remain significant after Holm correction ($p_{\mathrm{adj}}\le4.6\times10^{-5}$).
SSIM improves on 59 of 60 prompt-sparsity pairs.

\subsection{Other models, prompts, seeds, and video shapes}
\label{supp:generalize}

\begin{table}[t]
  \centering
  \small
  \setlength{\tabcolsep}{2.6pt}
  \begin{tabular}{@{}l cc cc cc cc@{}}
    \toprule
    & \multicolumn{2}{c}{90\%} & \multicolumn{2}{c}{95\%} & \multicolumn{2}{c}{97\%} & \multicolumn{2}{c}{99\%} \\
    \cmidrule(lr){2-3}\cmidrule(lr){4-5}\cmidrule(lr){6-7}\cmidrule(l){8-9}
    Method & LP. & Br. & LP. & Br. & LP. & Br. & LP. & Br. \\
    \midrule
    \sparge & .234 & 0 & .315 & 6 & .363 & 12 & .460 & 40 \\
    \solattn$^\dagger$ & .228 & 0 & .297 & 0 & .408 & 12 & .929 & 100 \\
    Uniform budget & .234 & 0 & .271 & 0 & .307 & 0 & .409 & 16 \\
    \textbf{\method} & \textbf{.194} & 0 & \textbf{.235} & 0 & \textbf{.276} & 0 & \textbf{.349} & 8 \\
    \bottomrule
  \end{tabular}
  \caption{\textbf{HunyuanVideo} (13B; 129 frames at 960$\times$544, 67{,}320 video tokens, 15 steps), 50 \motion prompts.
  LP.: mean LPIPS vs.\ dense; Br.: broken videos (\%).
  Sparsity counts pairs of video tokens; pairs with a text token stay exact for every method.
  $^\dagger$\solattn reaches 90.0, 95.0, 96.9, and 99.2\% sparsity, with its threshold chosen for each target on the first 20 of these prompts.}
  \label{tab:hunyuan}
\end{table}

\paragraph{HunyuanVideo.}
We repeat the comparison on HunyuanVideo~\cite{hunyuanvideo}, which the \solattn paper also evaluates (protocol in \cref{supp:evaluation-protocols}).
\cref{tab:hunyuan} reports all 50 prompts; the 30 prompts added after every knob was frozen give the same conclusions.
The picture is the same as on \wan, with the knee about two points higher.
\solattn breaks 12\% of its videos at 96.9\% sparsity and all of them at 99.2\%, and \sparge breaks 12\% at 97\% and 40\% at 99\%.
\method has the lowest LPIPS at every sparsity: it is 10--17\% below the uniform budget (37 to 46 of 50 prompts), 17--25\% below \sparge, and 15\% to 62\% below \solattn (45 to 50 of 50 prompts), with a 2.1--2.7\,dB higher PSNR than the uniform budget.
At 99\%, it breaks 8\% of the videos, half as many as the uniform budget.

\paragraph{Prompts from outside VBench.}
\motion comes from VBench.
To check that the results do not depend on this source, we run all methods on \wan with the 15 prompts of the \solattn code release (\cref{supp:evaluation-protocols}).
At 95\% and 97\% sparsity, \solattn breaks 27\% and 67\% of these videos (LPIPS 0.33 and 0.52) and \sparge 7\% at both (0.26 and 0.36); the uniform budget (0.16 and 0.18) and \method (0.15 and 0.17) break none.
\method has a lower LPIPS than \solattn and \sparge on all 15 prompts at both sparsities, and a lower LPIPS than the uniform budget on 12 and 11 of 15 prompts, by 9\% and 8\%.
The gain over the uniform budget is about half of that on \motion, whose prompts have more motion.

\paragraph{Randomly drawn prompts.}
We selected the \motion prompts for large motion.
To test whether the results depend on this selection, we run the main protocol on 30 randomly drawn VBench prompts (\cref{supp:evaluation-protocols}).
The knee is at least as severe on these prompts.
At 95\% sparsity, \solattn breaks 70\% of the videos and \sparge 27\%; at 97\%, they break 87\% and 67\%.
\method and the uniform budget break none.
\method has a lower LPIPS than \solattn and \sparge on all 30 prompts at both sparsities, by 65--76\%, and a lower LPIPS than the uniform budget on 26 of 30 prompts, by 13\% at 95\% (0.141 against 0.162) and 14\% at 97\% (0.164 against 0.190).
The gain over the uniform budget is smaller than on \motion (17--18\%) because these videos move less: over both prompt sets, the gain is 10--13\% for the third of the videos with the least motion and 18--20\% for the third with the most.

\begin{table}[t]
  \centering
  \small
  \setlength{\tabcolsep}{3pt}
  \begin{tabular}{@{}l cc cc cc cc@{}}
    \toprule
    & \multicolumn{4}{c}{95\%} & \multicolumn{4}{c}{97\%} \\
    \cmidrule(lr){2-5}\cmidrule(l){6-9}
    & \multicolumn{2}{c}{LPIPS} & \multicolumn{2}{c}{Br.} & \multicolumn{2}{c}{LPIPS} & \multicolumn{2}{c}{Br.} \\
    Seed & 0 & 1 & 0 & 1 & 0 & 1 & 0 & 1 \\
    \midrule
    \sparge & .366 & .449 & 13 & 37 & .533 & .583 & 73 & 73 \\
    \solattn & .349 & .349 & 20 & 17 & .488 & .617 & 43 & 77 \\
    Uniform budget & .176 & .253 & 0 & 0 & .200 & .293 & 0 & 7 \\
    \textbf{\method} & \textbf{.145} & \textbf{.193} & 0 & 0 & \textbf{.162} & \textbf{.220} & 0 & 0 \\
    \bottomrule
  \end{tabular}
  \caption{\textbf{A second noise seed} on \wan, 30 \motion prompts. Mean LPIPS vs.\ the dense video of the same seed; Br.: broken videos (\%). Baseline knobs are those of the main sweep.}
  \label{tab:seed}
\end{table}

\paragraph{A second seed.}
All results above use noise seed 0.
\cref{tab:seed} repeats 30 \motion prompts at 95\% and 97\% sparsity with seed 1 and compares each video with the dense video of the same seed.
The ranking of the methods is the same under both seeds.
\method breaks no video under either seed, and its LPIPS is 24\% and 25\% below the uniform budget under seed 1, on 28 of 30 prompts at both sparsities (18\% and 19\% under seed 0 on these prompts).
It is 45--64\% below \solattn and \sparge.
Seed 1 is harder for every method, because its dense videos change more from frame to frame.

\begin{table}[t]
  \centering
  \small
  \setlength{\tabcolsep}{2.4pt}
  \begin{tabular}{@{}l ccc ccc ccc@{}}
    \toprule
    & \multicolumn{3}{c}{95\%} & \multicolumn{3}{c}{97\%} & \multicolumn{3}{c}{99\%} \\
    \cmidrule(lr){2-4}\cmidrule(lr){5-7}\cmidrule(l){8-10}
    Method & LP. & Br. & Sp. & LP. & Br. & Sp. & LP. & Br. & Sp. \\
    \midrule
    \sparge & .136 & 0 & 2.08 & .185 & 0 & 2.13 & .698 & 90 & 2.19 \\
    \solattn & .335 & 20 & 1.96 & .581 & 60 & 2.00 & .354 & 10 & 2.08 \\
    Uniform & .119 & 0 & 1.87 & .130 & 0 & 1.97 & .169 & 0 & 2.06 \\
    \textbf{\method} & \textbf{.093} & 0 & 2.05 & \textbf{.112} & 0 & 2.09 & \textbf{.133} & 0 & 2.17 \\
    \bottomrule
  \end{tabular}
  \caption{\textbf{20-second videos} on \wan (321 frames at 480$\times$832, 126{,}360 tokens), 10 \motion prompts.
  LP.: mean LPIPS vs.\ dense; Br.: broken videos (\%); Sp.: median end-to-end speedup over dense generation (7{,}299\,s) on idle NVIDIA A40 GPUs.}
  \label{tab:long}
\end{table}

\paragraph{Longer videos.}
Sparse attention matters most for long videos, so we double the length to 321 frames (20 seconds) on \wan (\cref{supp:long-video-settings}).
\cref{tab:long} reports 10 \motion prompts at 95\%, 97\%, and 99\% sparsity.
\method has the lowest LPIPS at all three, 14--22\% below the uniform budget, and it breaks no video, even at 99\%.
Both baselines have a knee at this length too.
\solattn breaks 20\% and 60\% of its videos at 95\% and 97\%.
\sparge breaks none up to 97\%, where its DOVER technical score has already fallen to 10.8, against 18.9 for dense generation and 19.4 for \method, and it breaks 90\% of its videos at 99\%.

\begin{table}[t]
  \centering
  \small
  \setlength{\tabcolsep}{2.4pt}
  \begin{tabular}{@{}l ccc ccc ccc@{}}
    \toprule
    & \multicolumn{3}{c}{95\%} & \multicolumn{3}{c}{97\%} & \multicolumn{3}{c}{99\%} \\
    \cmidrule(lr){2-4}\cmidrule(lr){5-7}\cmidrule(l){8-10}
    Method & LP. & Br. & Sp. & LP. & Br. & Sp. & LP. & Br. & Sp. \\
    \midrule
    \sparge & .341 & 0 & 1.76 & .403 & 10 & 1.78 & .610 & 90 & 1.82 \\
    \solattn & .546 & 60 & 1.67 & .776 & 100 & 1.72 & .741 & 100 & 1.76 \\
    Uniform & .304 & 0 & 1.63 & .331 & 0 & 1.68 & .398 & 0 & 1.74 \\
    \textbf{\method} & \textbf{.281} & 0 & 1.74 & \textbf{.322} & 0 & 1.78 & \textbf{.375} & 0 & 1.81 \\
    \bottomrule
  \end{tabular}
  \caption{\textbf{Higher resolution} on \wan (81 frames at 720$\times$1280, 75{,}600 tokens), 10 \motion prompts.
  LP.: mean LPIPS vs.\ dense; Br.: broken videos (\%); Sp.: median end-to-end speedup over dense generation (3{,}084\,s) on idle NVIDIA A40 GPUs.}
  \label{tab:hd}
\end{table}

\paragraph{Higher resolution.}
All \wan results above are at 480$\times$832.
\cref{tab:hd} repeats 10 \motion prompts at 720$\times$1280 with 81 frames (\cref{supp:resolution-settings}).
The knee is sharper at this resolution: \solattn breaks 60\% of its videos at 95\% sparsity and all of them at 97\% and 99\%, and \sparge breaks 10\% at 97\% and 90\% at 99\%.
\method and the uniform budget break none.
\method has a lower LPIPS than \solattn and \sparge on all 10 prompts at every sparsity, and 3--8\% lower than the uniform budget.
\method is $1.74$--$1.81\times$ faster than dense generation, which equals \sparge within the variation between GPUs.

\subsection{Why does the anchor help?}
\label{supp:analysis}

\begin{table}[t]
  \centering
  \small
  \setlength{\tabcolsep}{4pt}
  \begin{tabular}{@{}lcccc@{}}
    \toprule
    Sparsity & 80\% & 90\% & 95\% & 98\% \\
    \midrule
    Skipped mass share & .20 & .41 & .69 & .86 \\
    \midrule
    Drop & .122 & .220 & .389 & .608 \\
    Pooled ($\vr{=}\bm0$, \solattn) & .069 & .127 & .251 & .360 \\
    Anchored ($\vr{=}$ mean query, \method) & \textbf{.051} & \textbf{.102} & \textbf{.231} & \textbf{.330} \\
    \bottomrule
  \end{tabular}
  \caption{\textbf{Local attention error by tail rule}, at the same exact blocks (uniform budget, \solattn ranking).
  Median relative $\ell_2$ error of the attention output over 256 random query rows in each of 720 head snapshots (Wan2.1-T2V-1.3B, 3 prompts, 5 layers, 4 denoising steps, 12 heads).
  First row: median share of attention mass in skipped blocks.}
  \label{tab:geometry}
\end{table}

To test the mechanism directly, we capture queries, keys, and values from Wan2.1-T2V-1.3B on 3 prompts (6{,}750 tokens; 5 layers, 4 denoising steps, 12 heads) and compare tail rules at identical exact blocks (\cref{tab:geometry}).
Three findings support \cref{sec:method}.
First, the skipped blocks carry most of the attention at high sparsity (69\% of the mass at 95\%), so the tail rule decides the output.
Second, over 19.5 million (query, block) pairs, every summary underestimates the block mass, as \cref{prop:sandwich} predicts (smallest log-gap $3.5\times10^{-5}$).
Third, anchoring at the mean query lowers the output error of pooled summaries at every sparsity, by 25\% at 80\% and 8\% at 95--98\%, and lowers the mass-weighted log-mass gap from 1.73 to 1.48 nats.

\begin{table}[t]
  \centering
  \small
  \setlength{\tabcolsep}{4pt}
  \begin{tabular}{@{}llcccc@{}}
    \toprule
    Router & Tail & 90\% & 95\% & 97\% & 99\% \\
    \midrule
    \multirow{2}{*}{Uniform} & pooled & .238 & .301 & .351 & .470 \\
     & anchored & \textbf{.178} & \textbf{.245} & \textbf{.300} & \textbf{.432} \\
    \midrule
    \multirow{2}{*}{Threshold} & pooled & .247 & .357 & .499 & .616 \\
     & anchored & \textbf{.181} & \textbf{.298} & \textbf{.463} & \textbf{.602} \\
    \bottomrule
  \end{tabular}
  \caption{\textbf{Attention error on \wan at fixed routing.}
  Relative $\ell_2$ error of the attention output of a call, on the dense trajectory of 4 \motion prompts (3 denoising steps, 4 layers, conditional branch).
  Within each router, both tail rules use the same exact blocks.}
  \label{tab:geometry14b}
\end{table}

The same holds on \wan itself (\cref{tab:geometry14b}).
With the routing fixed, anchoring lowers the error of an attention call under the uniform router by 25\% at 90\% sparsity, 19\% at 95\%, 15\% at 97\%, and 8\% at 99\%.
Under the threshold router the gain shrinks faster, to 7\% at 97\% and 2\% at 99\%, because starved rows dominate its error (\cref{tab:starved}).

Queries are spread out (on Wan2.1-T2V-1.3B, the median distance of a query from the anchor is 0.84 times its norm), yet a few anchors per head, one per query cluster, do not lower LPIPS further (\cref{supp:ablation}).

\subsection{Ablations}
\label{supp:ablation}

\begin{table}[t]
  \centering
  \small
  \setlength{\tabcolsep}{4pt}
  \begin{tabular}{@{}lcccc@{}}
    \toprule
    & \multicolumn{2}{c}{95\%} & \multicolumn{2}{c}{99\%} \\
    \cmidrule(lr){2-3}\cmidrule(l){4-5}
    Variant & LPIPS & PSNR & LPIPS & PSNR \\
    \midrule
    \method ($\lambda{=}1$) & .174 & 26.85 & .260 & 24.41 \\
    \midrule
    Strength $\lambda{=}0$ (pooled) & .225 & 26.54 & .335 & 24.80 \\
    Strength $\lambda{=}0.5$ & .195 & 26.45 & .304 & 24.02 \\
    Strength $\lambda{=}1.5$ & .163 & 27.08 & .258 & 24.59 \\
    One anchor per query block & .175 & 27.15 & .240 & 25.33 \\
    No forced diagonal band & .176 & 27.09 & .257 & 25.58 \\
    Ranking by anchored mass & .206 & 26.09 & .294 & 23.71 \\
    \bottomrule
  \end{tabular}
  \caption{\textbf{Ablations of \method} at a fixed number of exact blocks, 10 \motion prompts on \wan. Each row changes one design choice; $\lambda$ is the anchor strength. No variant breaks a video.}
  \label{tab:ablation}
\end{table}

\cref{tab:ablation} changes one design choice of \method at a time, at the same number of exact blocks.
With 10 prompts, we call a difference reliable only when the 95\% bootstrap interval of its paired difference excludes zero.

\emph{Anchor strength.}
Moving the anchor from the origin to the mean query helps monotonically: LPIPS falls from 0.225 at $\lambda{=}0$ to 0.195 at $\lambda{=}0.5$ and 0.174 at $\lambda{=}1$ at 95\% sparsity.
Overshooting the mean query helps further at 95\% (0.163 at $\lambda{=}1.5$, reliable) and makes no reliable difference at 99\%.
At 99\%, $\lambda{=}0$ has a 0.4\,dB higher PSNR than \method (not reliable) but a 29\% higher LPIPS (reliable).
We keep $\lambda{=}1$, which needs no tuning; choosing $\lambda$ on calibration prompts is a direct extension.

\emph{Number of anchors.}
One anchor per block of 64 queries, instead of one per head, gives each row a closer anchor.
It matches \method at 95\% sparsity and lowers LPIPS by 8\% at 99\% (0.240 against 0.260, reliable), with a 0.9\,dB higher PSNR.
It needs one set of summaries per query block, which makes an attention call 5.3$\times$ slower in our implementation, so we do not adopt it.
A few anchors per head do not recover this gain: with 2, 4, or 8 anchors per head ($k$-means centroids of its queries), LPIPS stays within 0.003 of \method at 95\% and 99\% sparsity (20 prompts, no reliable difference) and PSNR rises by at most 0.64\,dB, at 1.4--2.8$\times$ the time per call.
We therefore keep one anchor per head.

\emph{Routing.}
Removing the forced diagonal band leaves LPIPS unchanged and raises PSNR by 0.2\,dB at 95\% and 1.2\,dB at 99\% (both reliable), so the band is not needed; we keep it for comparability with \solattn's router.
Ranking the blocks by their anchored mass instead of the pooled score is worse at both sparsities (LPIPS +0.032 and +0.034, reliable).

\subsection{\method as a plug-in tail rule}
\label{supp:plug}

\begin{table}[t]
  \centering
  \footnotesize
  \setlength{\tabcolsep}{2.4pt}
  \begin{tabular}{@{}ll cccccc@{}}
    \toprule
    Router & Tail & 80\% & 85\% & 90\% & 95\% & 97\% & 99\% \\
    \midrule
    \multirow{3}{*}{\shortstack[l]{\sparge\\top-$k$}} & drop & .131 & .145 & .187 & .361\,(3) & .535\,(15) & .733\,(20) \\
     & pooled & .110 & .118 & .131 & .170 & .196 & .252 \\
     & anchored & .095 & .102 & .112 & .138 & .158 & .204 \\
    \midrule
    \multirow{2}{*}{\shortstack[l]{\solattn\\threshold}} & pooled & .108 & .114 & .142 & .329\,(3) & .493\,(10) & .398\,(6) \\
     & anchored & \textbf{.093} & .100 & .112 & .392\,(5) & .760\,(19) & .585\,(17) \\
    \midrule
    \multirow{2}{*}{\shortstack[l]{Threshold\\+ floor}} & pooled & .108 & .117 & .131 & .167 & .198 & .252 \\
     & anchored & \textbf{.093} & \textbf{.098} & \textbf{.109} & .132 & .155 & .224 \\
    \midrule
    \multirow{2}{*}{Uniform} & pooled & .112 & .123 & .134 & .165 & .193 & .238 \\
     & \method & .095 & .101 & \textbf{.109} & \textbf{.129} & \textbf{.147} & \textbf{.196} \\
    \bottomrule
  \end{tabular}
  \caption{\textbf{Anchored summaries on other routers.} Mean LPIPS vs.\ dense on 20 \motion prompts; number of broken videos out of 20 in parentheses when non-zero. \method is the uniform router with the anchored tail.
  Each router keeps its own block selection; only the treatment of skipped blocks changes, and all arms except stock \sparge (top row) run in the \solattn kernel.
  The anchored bare threshold runs with the threshold frozen for \solattn and therefore reaches a higher sparsity than its target (95.5, 97.7, and 99.4\% at the last three targets).
  With the threshold recalibrated (95.1, 96.5, and 99.0\% sparsity), its LPIPS is .289\,(2), .669\,(18), and .621\,(17).}
  \label{tab:plug}
\end{table}

The anchored summary changes only how skipped blocks enter the softmax, so it applies to any block router.
\cref{tab:plug} adds it to the \sparge top-$k$ map and to \solattn's threshold, with and without a per-row floor.

\emph{Routers with a per-row minimum.}
On the top-$k$ map of \sparge, pooled summaries remove the knee and anchored summaries improve on them at every sparsity, by 14--19\% LPIPS: at 99\% sparsity, LPIPS goes from 0.733 (drop) to 0.252 (pooled) to 0.204 (anchored), and no video breaks.
The threshold router with a floor behaves the same way (11--22\% lower LPIPS with anchoring).
The choice of router matters little once the tail is anchored: the three anchored arms with a per-row minimum are within 0.004 LPIPS of each other up to 90\% sparsity, and the uniform router has the lowest LPIPS from 95\% upward.

\emph{The bare threshold.}
Without a floor, anchoring helps \solattn's threshold up to 90\% sparsity (0.112 against 0.142) but does not rescue it above: with the threshold recalibrated to the target sparsity, LPIPS is 0.669 against 0.493 at 97\%.
Its failure comes from starved rows (\cref{tab:starved}), which no summary repairs, as the two-cause account of \cref{sec:causes} predicts: a better tail fixes dropped tails, and only a per-row minimum fixes starved rows.
At fixed routing, anchoring still lowers the attention error on every prompt; at 99\% sparsity, part of the loss is routing feedback, as anchored outputs change the downstream queries and keys so that the threshold keeps fewer blocks (0.48\% against 0.81\% density) and starves more rows (87\% against 75\%).
A per-row floor prevents this starvation, and with it anchoring helps at every sparsity (\cref{tab:plug}).

\subsection{Runtime verification}
\label{supp:exp-verify}

\cref{tab:verify} applies \cref{alg:verify} to each method at 97\% sparsity, with $\tau{=}0.4$ and $\alpha{=}0.2$ chosen on the 3 calibration prompts (\cref{tab:vcal}).
A call that contains more than 20\% of rows with a relative error above 0.4 is returned with probability at most $(E{+}1)\delta=4\%$; the criterion targets collapse, not small errors.

\emph{The check is cheap when the method is reliable.}
\method escalates 25\% of its calls, never falls back to dense attention, computes 5.2\% of dense attention, and takes 4.5\% longer.
The baselines escalate 70--88\% of their calls and compute 17--24\% of dense attention, 6--7 times their budget, which adds 14--36\% to the generation time.
The check still lowers their share of broken videos, from 69\% to 3\% for \solattn and from 79\% to 11\% for \sparge, but plain \solattn at 80\% sparsity is both cheaper and more faithful than verified \solattn at 97\% (LPIPS 0.126 against 0.253).
A reliable sparse method is therefore what makes certification affordable.

\begin{table}[t]
  \centering
  \small
  \setlength{\tabcolsep}{3pt}
  \begin{tabular}{@{}lccccccc@{}}
    \toprule
    Sp. & $\tau$ & \multicolumn{2}{c}{LPIPS} & Escal. & Dense & Work & Time \\
    \midrule
    95\% & 0.4 & .145 & .138 & 14.5 & 0.0 & 6.7 & +3.7 \\
    97\% & 0.4 & .162 & .145 & 32.4 & 0.0 & 6.2 & +8.2 \\
    97\% & 0.3 & .162 & .131 & 58.6 & 0.3 & 14.9 & +25.3 \\
    99\% & 0.4 & .209 & .164 & 63.9 & 3.5 & 9.6 & +19.8 \\
    \bottomrule
  \end{tabular}
  \caption{\textbf{Operating points of the check for \method}, 30 \motion prompts, $\alpha{=}0.2$.
  LPIPS without and with the check; other columns as in \cref{tab:verify}. No video breaks in any row.}
  \label{tab:verify-ops}
\end{table}

\begin{table}[t]
  \centering
  \small
  \setlength{\tabcolsep}{2.6pt}
  \begin{tabular}{@{}lc cc cc cccc@{}}
    \toprule
    & & \multicolumn{2}{c}{Broken} & \multicolumn{2}{c}{LPIPS} & & & & \\
    \cmidrule(lr){3-4}\cmidrule(lr){5-6}
    Setting & $n$ & w/o & with & w/o & with & Esc. & Dense & Work & Time \\
    \midrule
    99\% & 12 & 2 & \textbf{0} & .451 & .339 & 61.7 & 1.5 & 6.6 & +15.7 \\
    95\%$^\ast$ & 20 & 2 & \textbf{1} & .342 & .310 & 18.7 & 0.0 & 7.5 & +7.0 \\
    97\%$^\ast$ & 20 & 5 & \textbf{1} & .365 & .315 & 33.9 & 0.0 & 7.0 & +13.3 \\
    \bottomrule
  \end{tabular}
  \caption{\textbf{The check where \method breaks videos.} Broken: number of broken videos without and with the check.
  99\%: the 2 \motion prompts that \method breaks at 99\% sparsity and the 10 with the next-highest LPIPS. $^\ast$: no dense warmup steps, prompts 1000--1019.
  Other columns as in \cref{tab:verify}.}
  \label{tab:verify-breaks}
\end{table}

\emph{The check rescues \method where it breaks.}
\method breaks videos in two settings: at 98--99\% sparsity (3 videos in the sweep) and without the dense warmup (\cref{supp:runtime}).
\cref{tab:verify-breaks} runs the check there, with the same $\tau$ and $\alpha$.
All 3 videos that break at 98\% and 99\% sparsity are intact with the check, at 9--16\% more generation time, and no intact video breaks.
Without warmup, the check rescues 5 of the 7 broken videos (\cref{supp:check-failures}).
The check lowers the mean LPIPS by 0.03--0.11 in these settings.

\emph{Other operating points.}
\cref{tab:verify-ops} runs the check for \method at other sparsities and tolerances; no video breaks in any row.
At 95\% sparsity it adds 4\% to the generation time and never falls back to dense attention; at 99\%, it adds 20\%.

\emph{The certificate holds.}
In the audit of \cref{supp:check-audit}, at most 0.08\% of the accepted calls violate the certified bound, for all three methods at 95\%, 97\%, and 99\% sparsity and for \method on 10 held-out prompts.

\subsection{Runtime}
\label{supp:runtime}

\begin{table}[t]
  \centering
  \small
  \setlength{\tabcolsep}{2.2pt}
  \begin{tabular}{@{}lccccccc@{}}
    \toprule
    & \multicolumn{5}{c}{Time per call (ms) $\downarrow$} & \multicolumn{2}{c}{Speedup of ours vs.} \\
    \cmidrule(lr){2-6}\cmidrule(l){7-8}
    Sp. & \svgtwo & Sol & Sparge & Unif. & Ours & dense & Sol \\
    \midrule
    80\% & 731 & 406 & \textbf{166} & 404 & 212 & 3.7$\times$ & 1.9$\times$ \\
83\% & 633 & 351 & \textbf{144} & 350 & 183 & 4.3$\times$ & 1.9$\times$ \\
85\% & 578 & 315 & \textbf{131} & 315 & 164 & 4.8$\times$ & 1.9$\times$ \\
88\% & 477 & 261 & \textbf{109} & 262 & 136 & 5.8$\times$ & 1.9$\times$ \\
90\% & -- & 224 & \textbf{93} & 226 & 117 & 6.8$\times$ & 1.9$\times$ \\
92\% & -- & 189 & \textbf{79} & 191 & 98 & 8.1$\times$ & 1.9$\times$ \\
94\% & -- & 152 & \textbf{64} & 155 & 79 & 10.0$\times$ & 1.9$\times$ \\
95\% & -- & 134 & \textbf{56} & 137 & 70 & 11.4$\times$ & 1.9$\times$ \\
96\% & -- & 116 & \textbf{48} & 120 & 60 & 13.2$\times$ & 1.9$\times$ \\
97\% & -- & 97 & \textbf{40} & 103 & 51 & 15.6$\times$ & 1.9$\times$ \\
98\% & -- & 79 & \textbf{33} & 86 & 40 & 19.9$\times$ & 2.0$\times$ \\
99\% & -- & 61 & \textbf{25} & 69 & 29 & 27.0$\times$ & 2.1$\times$ \\
\bottomrule

  \end{tabular}
  \caption{\textbf{One self-attention call} of \wan (40 heads, 63{,}960 tokens, layer 20, step 10) on idle NVIDIA A40 GPUs; median over 3 GPUs of the median of 30 warm runs (\svgtwo: one GPU). Dense attention takes 789\,ms.
  Baseline knobs are set so that every method computes the same share of attention on this call.
  Sol: \solattn; Sparge: \sparge; Unif.: uniform budget; Ours: \method.
  \solattn and the uniform budget run the \solattn Triton reference kernel; \sparge runs its 8-bit CUDA kernel and evaluates no summaries, and at equal LPIPS it generates videos more slowly than \method (\emph{Speed at equal fidelity}, below).}
  \label{tab:kernel-full}
\end{table}

\begin{table}[t]
  \centering
  \small
  \setlength{\tabcolsep}{2.2pt}
  \begin{tabular}{@{}l ccc cccc@{}}
    \toprule
    & \multicolumn{3}{c}{At 95\% sparsity} & \multicolumn{4}{c}{Speedup} \\
    \cmidrule(lr){2-4}\cmidrule(l){5-8}
    Method & Total & Attn. & PSNR & 90\% & 95\% & 97\% & 99\% \\
    \midrule
    Dense & 2{,}274 & 979 & -- & \multicolumn{4}{c}{1.00$\times$} \\
    \solattn & 1{,}453 & 170 & 24.73 & 1.46 & 1.57 & 1.61 & 1.67 \\
    \sparge & 1{,}357 & 68 & 21.86 & 1.63 & 1.68 & 1.70 & 1.72 \\
    Uniform & 1{,}451 & 165 & 26.51 & 1.46 & 1.57 & 1.61 & 1.66 \\
    \method & 1{,}368 & 81 & \textbf{26.83} & 1.60 & 1.66 & 1.69 & 1.73 \\
    \bottomrule
  \end{tabular}
  \caption{\textbf{End-to-end generation} on NVIDIA A40 GPUs; median over 5 \motion prompts.
  Total and Attn.: seconds for the whole generation (dense warmup, all other layers, VAE decoding) and for the sparse-stage self-attention calls. PSNR in dB against dense.
  Speedup: dense time over sparse time. Every run, dense included, is timed with one generation per GPU and all 8 GPUs of the node generating.}
  \label{tab:e2e}
\end{table}

\paragraph{One attention call.}
\cref{tab:kernel-full} times one self-attention call in isolation.
The \method kernel (\cref{sec:kernel}) is 11.4$\times$ faster than dense attention at 95\% sparsity and 27.0$\times$ faster at 99\%; across the 3 GPUs we timed, these speedups vary by at most 4\%.
It is 1.9--2.1$\times$ faster than \solattn's reference kernel at every sparsity, although both compute the same exact blocks and the same number of summaries, and it is 3.5$\times$ faster than \svgtwo at 80\% sparsity.
\sparge's 8-bit kernel, which evaluates no summaries, is $1.15$--$1.27\times$ faster per call, at the fidelity loss of \cref{tab:main}.
Of the sparse kernels, ours needs the least memory per call (\cref{supp:kernel-memory}).

\paragraph{End to end.}
\cref{tab:e2e} times full generations.
All sparse methods are $1.57$--$1.68\times$ faster than dense generation at 95\% sparsity, and \method is $1.66\times$ faster, which equals \sparge within the variation between GPUs (the same job differs by up to 5\% across the GPUs of a node).
From 90\% to 99\% sparsity, \method is $1.60$--$1.73\times$ faster than dense generation, against $1.46$--$1.67\times$ for \solattn; its advantage over \solattn is largest at 90\%, where attention is a larger share of the sparse generation time.
Sparse-stage self-attention is 43\% of the dense generation time, so even a free attention call would give $1.76\times$; \method reaches $1.66\times$ at 95\% sparsity.
The rest is the dense warmup, cross-attention, the feed-forward layers, and decoding, which are orthogonal to this work.
At nearly equal speed, \method is 2.1\,dB above \solattn and 5.0\,dB above \sparge in PSNR on these prompts.

\paragraph{Speed at equal fidelity.}
A user picks the fastest setting that is good enough, so \cref{fig:pareto} plots end-to-end speedup against LPIPS for every setting we timed, including lower sparsities for the baselines.
No baseline setting is both faster and more faithful than a setting of \method.
\method at 95\% sparsity has LPIPS 0.160; the fastest timed \solattn setting with an equal or lower LPIPS is 88\% sparsity (0.151), which is 14\% slower, and the fastest such \sparge setting is 80\% (0.149), which is 8\% slower.
For \method at 97\% (0.184), these settings are \solattn at 90\% and \sparge at 85\%, which are 16\% and 7\% slower.
These baseline settings have a slightly lower LPIPS than \method, by 0.006--0.018, so the comparison is conservative for \method.

\paragraph{Shorter warmup.}
\begin{table}[t]
  \centering
  \small
  \setlength{\tabcolsep}{2.2pt}
  \begin{tabular}{@{}l ccc ccc ccc@{}}
    \toprule
    & \multicolumn{3}{c}{4 warmup steps} & \multicolumn{3}{c}{2 warmup steps} & \multicolumn{3}{c}{no warmup} \\
    \cmidrule(lr){2-4}\cmidrule(lr){5-7}\cmidrule(l){8-10}
    Method & LP. & Br. & Sp. & LP. & Br. & Sp. & LP. & Br. & Sp. \\
    \midrule
    \solattn & .329 & 15 & 1.56 & .365 & 20 & 1.69 & .507 & 60 & 1.81 \\
    \sparge & .361 & 15 & 1.69 & .478 & 45 & 1.84 & .615 & 85 & 2.03 \\
    Uniform & .165 & 0 & 1.58 & .249 & 0 & 1.70 & .393 & 25 & 1.84 \\
    \method & \textbf{.129} & \textbf{0} & 1.66 & \textbf{.208} & \textbf{0} & 1.81 & \textbf{.340} & \textbf{10} & 2.00 \\
    \bottomrule
  \end{tabular}
  \caption{\textbf{Dense warmup at 95\% sparsity}, 20 \motion prompts on \wan. LP.: mean LPIPS vs.\ dense. Br.: broken videos (\%). Sp.: end-to-end speedup over dense generation, timed on 5 prompts in one queue (dense: 2{,}278\,s). The first layer stays dense in all settings.}
  \label{tab:warmup}
\end{table}
The warmup is the largest part of the remaining cost, so we shorten it from 4 dense denoising steps to 2 and to none (\cref{tab:warmup}).
With 2 warmup steps, \method breaks no video and is $1.81\times$ faster than dense generation at 95\% sparsity, and it is both faster and more faithful than \solattn and \sparge with 4 warmup steps.
Without warmup, \method reaches $2.00\times$ and remains the most faithful method, while the baselines break 60--85\% of their videos; the runtime check repairs most of its broken videos (\cref{tab:verify-breaks}).
The first denoising steps need more attention than later ones, so the warmup trades speed for fidelity for every method.

\paragraph{HunyuanVideo.}
On HunyuanVideo, attention takes 80\% of the dense generation time, and the sparse methods are faster end to end.
At 95\% sparsity, generation takes 545\,s with \method against 1{,}342\,s dense ($2.46\times$), and 568--576\,s with the baselines ($2.33$--$2.36\times$); at 97\%, \method is $2.50\times$ faster and the baselines $2.37$--$2.40\times$.
\method is the fastest method on this model, by 4--6\% (5 prompts, one job per GPU with all 8 GPUs of the node busy).

\paragraph{Longer videos.}
The end-to-end speedup grows with the video length, because attention takes a larger share of the time.
On 321-frame \wan videos, \method is $2.05\times$ faster than dense generation at 95\% sparsity and $2.17\times$ at 99\% (\cref{tab:long}), against $1.66\times$ and $1.73\times$ at 161 frames; \sparge is within 2\% of these speedups.

\subsection{Step caching}
\label{supp:step-caching}
\begin{table}[t]
  \centering
  \small
  \setlength{\tabcolsep}{4pt}
  \begin{tabular}{@{}lcccc@{}}
    \toprule
    Method & LPIPS\,$\downarrow$ & PSNR\,$\uparrow$ & Time (s) & Speedup \\
    \midrule
    TeaCache~\cite{teacache} & .340 & 25.46 & 835 & 2.75$\times$ \\
    \method & \textbf{.173} & \textbf{26.86} & 1{,}367 & 1.68$\times$ \\
    \method + TeaCache & .270 & 25.41 & \textbf{546} & \textbf{4.20}$\times$ \\
    \bottomrule
  \end{tabular}
  \caption{\textbf{\method at 95\% sparsity with step caching} on \wan, 10 \motion prompts; dense generation takes 2{,}294\,s. TeaCache runs at its default threshold and computes 14 of the 40 transformer calls.
  No video breaks.}
  \label{tab:teacache}
\end{table}
Caching reuses transformer outputs across denoising steps and sparse attention makes each computed step cheaper, so the two combine (\cref{tab:teacache}).
With TeaCache~\cite{teacache}, \method generates $4.20\times$ faster than dense generation, close to the product of the two speedups ($4.62\times$).
Adding \method to TeaCache makes it $1.53\times$ faster and also lowers its LPIPS, from 0.340 to 0.270; at its default threshold, caching costs more fidelity than 95\% sparse attention does (0.173 for \method alone).

\subsection{Further baseline: XAttention}
\label{supp:more-baselines}
We add XAttention~\cite{xattention}, a training-free block-sparse method, on \motion prompts 1000--1019 with the main protocol and compare it with \method on the same prompts (\cref{tab:more-baselines}).

\begin{table}[t]
  \centering
  \small
  \setlength{\tabcolsep}{4pt}
  \begin{tabular}{@{}lccccc@{}}
    \toprule
    Method & Sparsity (\%) & LPIPS\,$\downarrow$ & PSNR\,$\uparrow$ & SSIM\,$\uparrow$ & Br.\,$\downarrow$ \\
    \midrule
    XAttention & 94.9 & .788 & 19.69 & .607 & 20 \\
    \method & 95.0 & \textbf{.129} & \textbf{29.92} & \textbf{.859} & \textbf{0} \\
    \midrule
    XAttention & 97.0 & .833 & 18.11 & .570 & 20 \\
    \method & 97.0 & \textbf{.148} & \textbf{29.21} & \textbf{.853} & \textbf{0} \\
    \midrule
    XAttention & 99.1 & .971 & 13.56 & .375 & 20 \\
    \method & 99.0 & \textbf{.196} & \textbf{27.25} & \textbf{.830} & \textbf{0} \\
    \bottomrule
  \end{tabular}
  \caption{\textbf{XAttention against \method} on \wan, \motion prompts 1000--1019 (20 prompts). XAttention breaks every video from 95\% upward; \method breaks none. Br.: broken videos of 20. Bold: best at each sparsity.}
  \label{tab:more-baselines}
\end{table}

XAttention scores each block by antidiagonal sums of its attention logits, keeps the blocks whose scores reach a threshold, and drops the rest.
We use the official scoring code with the settings of its video integration (stride 8, blocks of 128 tokens) and calibrate only the threshold, per target, on the 3 calibration prompts.
We did not install its block-sparse executor; instead, we run its block mask as exact block-sparse attention in the masked kernel of \solattn. This changes only the speed, so we report no times.
XAttention breaks all 20 videos at 95\%, 97\%, and 99\% sparsity (LPIPS 0.79--0.97), while \method breaks none (0.13--0.20) and has the lower LPIPS on all 20 prompts at every sparsity.
Like \sparge, XAttention drops its skipped blocks, so its failure is a case of dropped tails (\cref{sec:causes}).

\section{Qualitative Results}
\label{sec:qual}

\subsection{Example selection}
\label{supp:qual-selection}
\begin{figure*}[t]
  \centering
  \includegraphics[width=\linewidth]{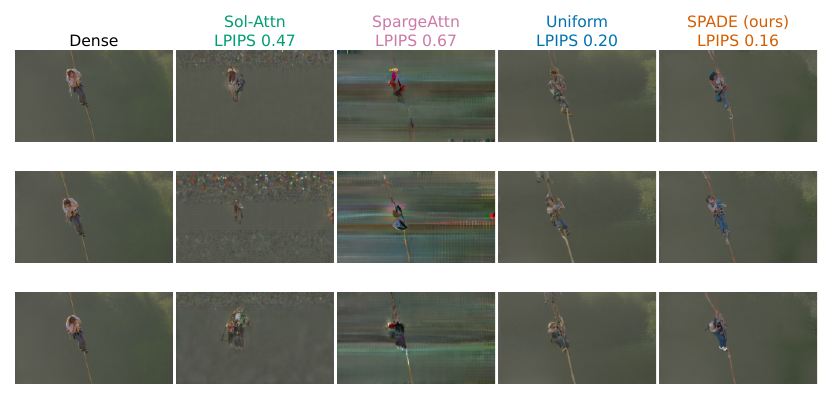}\\[2pt]
  \includegraphics[width=\linewidth]{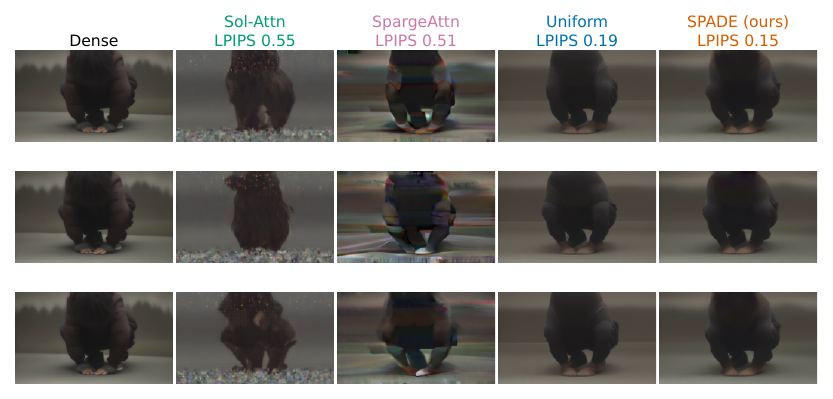}
  \caption{\textbf{More examples at 97\% sparsity}, frames 20, 80, and 150. Top: ``A person is climbing a rope.'' Bottom: ``A person is squat.'' Both prompts sit near the median of the \method-versus-uniform gain.}
  \label{fig:qual}
\end{figure*}

The teaser prompt (``A person is catching or throwing frisbee'') and the two prompts of \cref{fig:qual} sit near the median of the per-prompt LPIPS gain of \method over the uniform budget at 97\% sparsity; we chose them by this rule, not by visual appeal.
\cref{fig:qual} compares \method with the uniform budget, which shares its router and budget, and with \solattn and \sparge on two of these prompts; \cref{supp:qual-baselines} compares it with \svgtwo, \solattn, and \sparge on randomly drawn prompts.

\subsection{Comparison with existing methods}
\label{supp:qual-baselines}
\begin{figure*}[p]
  \centering
  \includegraphics[width=\linewidth]{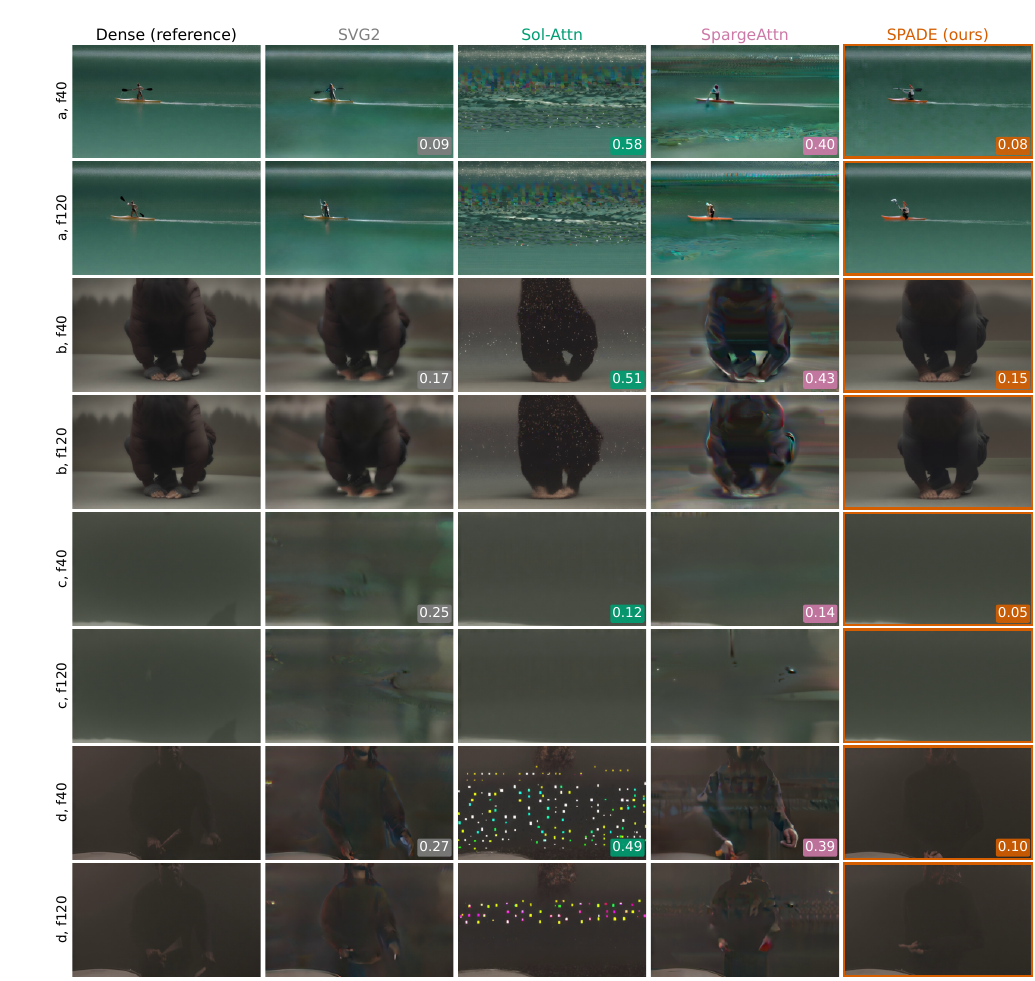}
  \caption{\textbf{\method against existing methods at 95\% sparsity} on \wan. Rows: frames 40 and 120 (of 161) of four randomly drawn prompts (a)--(d), listed in \cref{supp:qual-baselines}. Badges: LPIPS of the video against the dense video (lower is better). \method is outlined.}
  \label{fig:qual-95}
\end{figure*}

\begin{figure*}[p]
  \centering
  \includegraphics[width=\linewidth]{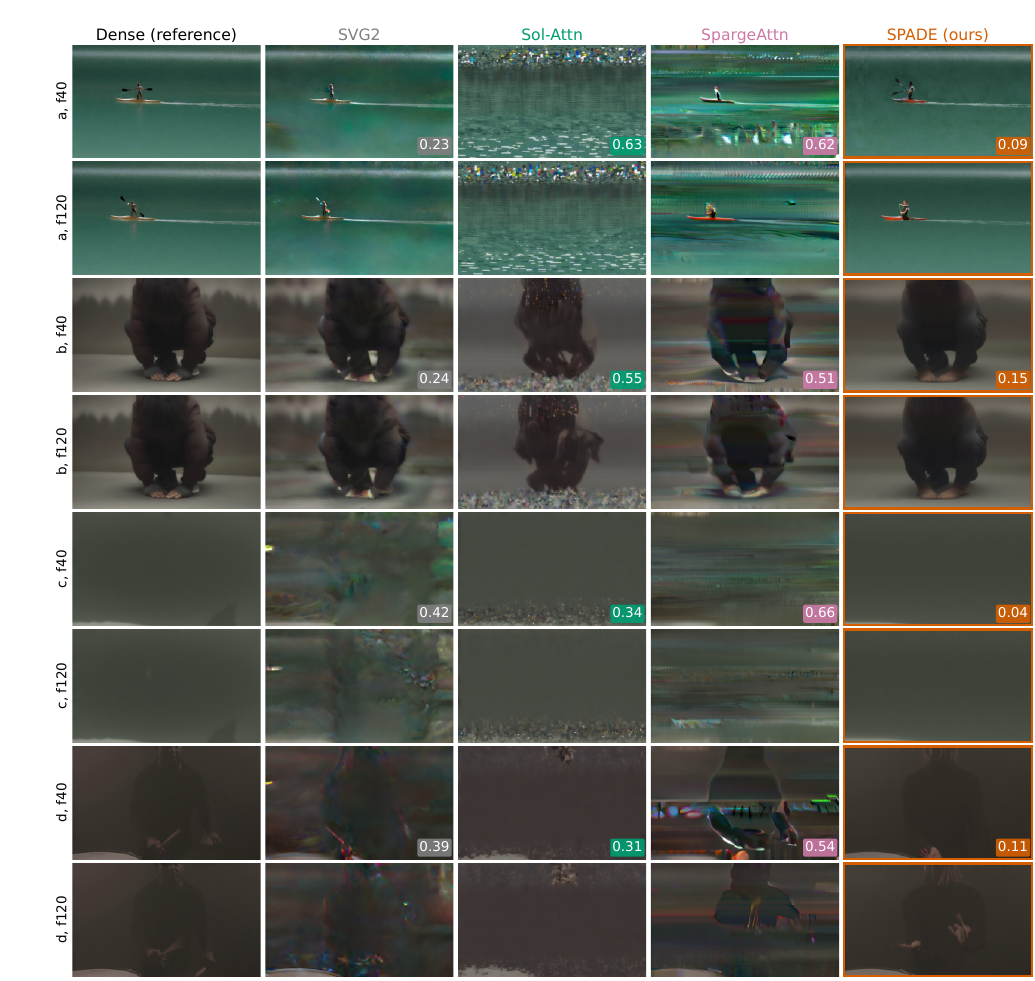}
  \caption{\textbf{\method against existing methods at 97\% sparsity}; same prompts, frames, and badges as \cref{fig:qual-95}. \svgtwo uses the relaxed setting of \cref{supp:svg2-relaxed}.}
  \label{fig:qual-97}
\end{figure*}

\begin{figure*}[p]
  \centering
  \includegraphics[width=\linewidth]{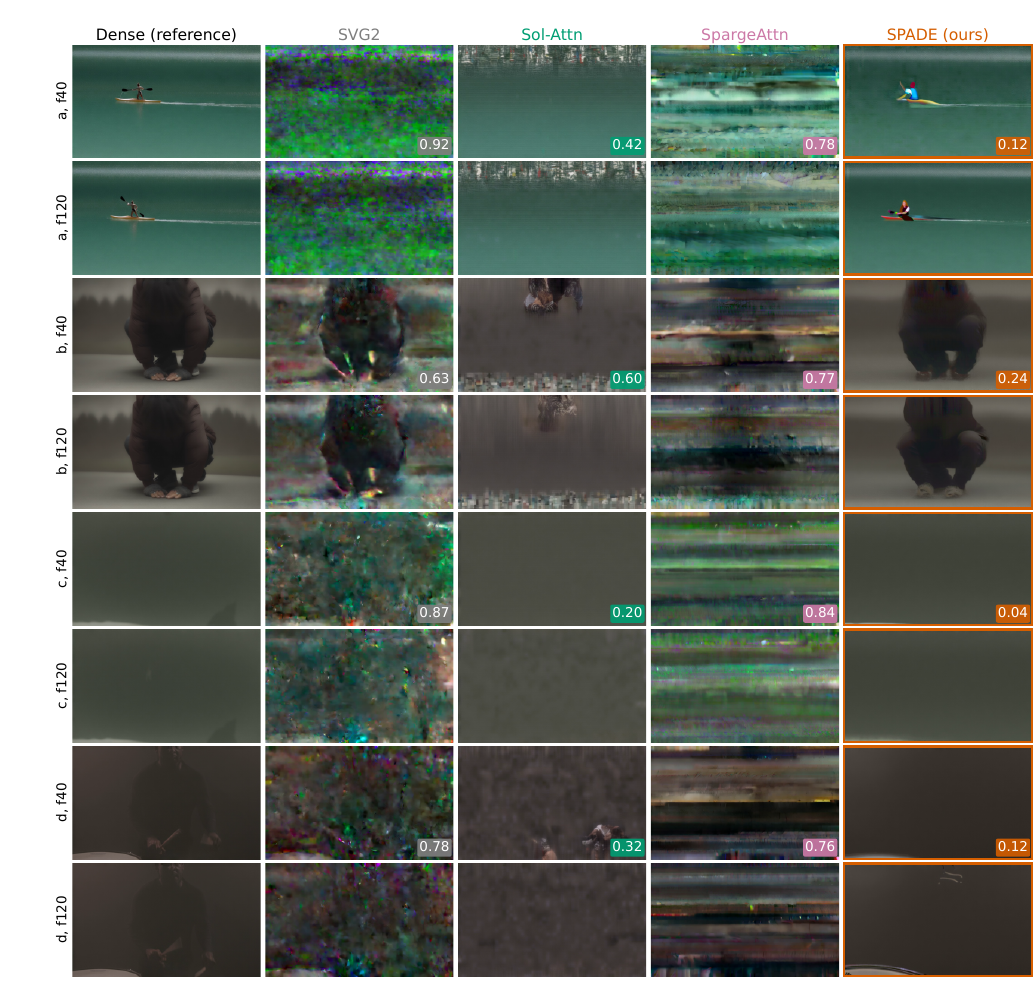}
  \caption{\textbf{\method against existing methods at 99\% sparsity}; same prompts, frames, and badges as \cref{fig:qual-95}. \svgtwo uses the relaxed setting of \cref{supp:svg2-relaxed}.}
  \label{fig:qual-99}
\end{figure*}

\cref{fig:qual-95,fig:qual-97,fig:qual-99} compare \method with \svgtwo~\cite{svg2}, \solattn~\cite{solattn}, and \sparge~\cite{spargeattn} on \wan at 95\%, 97\%, and 99\% sparse-stage sparsity.
To avoid selecting by outcome, we draw 4 prompts at random (seed 0) from \motion prompts 1000--1019, excluding the 5 development prompts among them, and show the same prompts and frames at every sparsity:
(a)~``A person is canoeing or kayaking,'' (b)~``A person is squat,'' (c)~``A person is throwing axe,'' and (d)~``A person is air drumming.''
Above 88.7\% sparsity, \svgtwo uses the relaxed setting of \cref{supp:svg2-relaxed}.
\method has the lowest LPIPS on all 4 prompts at all three sparsities.
At 95\%, \svgtwo stays close to dense generation on (a) and (b), while \solattn and \sparge already show block artifacts, noise, or a distorted subject.
At 97\% and 99\%, the baselines lose the subject or the scene in most videos, whereas \method keeps the layout, the subject, and its pose (LPIPS 0.04--0.24).

\end{document}